%% file: main.tex
\documentclass[10pt,twocolumn,letterpaper]{article}

\usepackage[pagenumbers]{cvpr} %

\input{preamble}

\definecolor{cvprblue}{rgb}{0.21,0.49,0.74}
\usepackage[breaklinks,colorlinks,allcolors=cvprblue]{hyperref}

\def\confName{CVPR}
\def\confYear{2027}

\title{\method: The Future as a Query for World Motion Models}

\definecolor{projectlink}{cmyk}{0,1,0,0}
\author{%
  \large
  Xiaoqian Liang\textsuperscript{1}\quad
  Hongyuan Chen\textsuperscript{1}\quad
  Yongshan Zhu\textsuperscript{1}\quad
  Binbin Huang\textsuperscript{2}\quad
  Anpei Chen\textsuperscript{1}\\[8pt]
  \textsuperscript{1}Westlake University\quad
  \textsuperscript{2}The University of Hong Kong\\[4pt]
  \href{https://yubel426.github.io/AMoMo}{\textcolor{cvprblue}{\texttt{https://yubel426.github.io/AMoMo}}}
}

\makeatletter
\patchcmd{\@maketitle}{\vskip .375in}{\vskip 0pt}{}{}
\patchcmd{\@maketitle}{\vspace*{24pt}}{\vspace*{8pt}}{}{}
\g@addto@macro\@maketitle{\vspace{-13.5pt}\input{figures/teaser}}
\patchcmd{\abstract}{\vspace*{12pt}}{\vspace{8pt}\setlength{\parskip}{0pt}}{}{}
\patchcmd{\endabstract}{\vspace*{12pt}}{\vspace*{0pt}}{}{}
\makeatother

\begin{document}
\maketitle
\input{sec/0_abstract}    
\input{sec/1_intro}
\input{sec/2_related_anpei}

\input{sec/3_method_anpei}
\input{sec/4_experiments}

\input{sec/5_conclusion}

\section*{Acknowledgments}
This work was supported by the National Natural Science Foundation of China (Grant No.~62606405).

{
    \small
    \bibliographystyle{ieeenat_fullname}
    \bibliography{main}
}
\input{sec/X_suppl}

\end{document}

%% file: preamble.tex
\newcommand{\method}{AMoMo\xspace}

\usepackage{CJKutf8}
\usepackage{multirow}
\usepackage{tikz}
\usetikzlibrary{arrows.meta,calc}
\definecolor{DeltaColor}{rgb}{0.039,0.73,0.71}
\definecolor{SigmaColor}{rgb}{0.98,0.45,0.0}
\definecolor{AlphaColor}{rgb}{0,0,0.8}
\definecolor{BetaColor}{rgb}{0.8,0,0.8}
\definecolor{GammaColor}{rgb}{0.514,0.34,0.224}
\definecolor{EpsilonColor}{rgb}{0.353,0.725,0.906}
\definecolor{PurpleColor}{HTML}{9839ff}
\definecolor{RedColor}{rgb}{0.949,0.275, 0.224}
\definecolor{citecolor}{HTML}{0071bc}

%% file: figures/teaser.tex
\begin{minipage}{\textwidth}
  \centering
  \includegraphics[width=\linewidth]{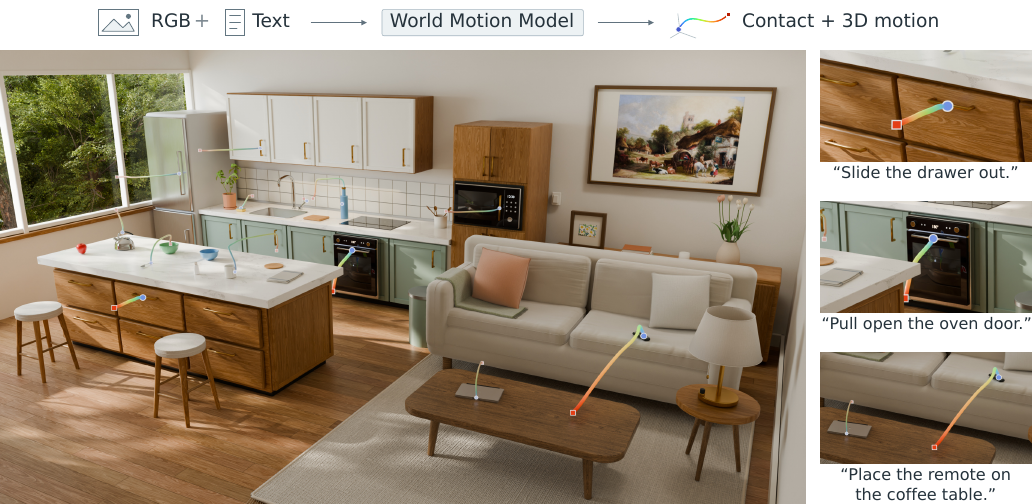}
  \captionof{figure}{
  \textbf{Ask, and the scene moves. } Given an RGB image and a text instruction, \method predicts a contact point and a 3D trajectory starting at that point. The main panel overlays predictions for multiple instructions on the shared scene. The right panels show three close-ups with their corresponding instructions. Circles and squares mark trajectory starts and ends. 
  }
  \label{fig:teaser}
\end{minipage}
\par\vspace{22pt}

%% file: sec/0_abstract.tex
\begin{abstract}

We introduce \method, a world motion model that uses \emph{the future as a query} to predict contact and the subsequent metric 3D motion from a single RGB image and a language instruction.
In one forward pass of a pretrained video diffusion transformer, we aggregate the attention from future tokens to the observed tokens on the image grid and fuse it with instruction-conditioned features from observed frame, without generating any future image.
A decoder combines this readout with the observed depth to predict a heatmap and a depth map for each waypoint, and camera geometry lifts them into 3D.
We train the decoder jointly with LoRA adapters in the video DiT, using trajectory supervision only.
Across seven test sets, \method lowers the average displacement error to 13.8\,cm from 24.7\,cm for the strongest baseline, and runs in 0.35\,s per prediction.

\end{abstract}

%% file: sec/1_intro.tex
\begingroup
\setlength{\parskip}{1pt}
\section{Introduction}
\label{sec:intro}

Interacting with objects is a fundamental human skill and an essential capability for embodied intelligence.
Opening a drawer requires choosing where to grasp and anticipating how the grasped part will move.
A contact point identifies the beginning of the interaction; its subsequent trajectory describes the intended motion.
Predicting both provides a geometric account of where and how to interact~\cite{mo2021where2act,bahl2023vrb,wang2026afun}.
We study this \emph{affordance motion} from a single RGB image and a language instruction, with the contact point and future waypoints expressed in metric 3D (\cref{fig:teaser}).
The central challenge is to bring knowledge of future motion to bear on a specific location in the current image.
\par
\endgroup

Video models offer a source of this knowledge through pretraining on how scenes evolve~\cite{blattmann2023stablevideo,wan2025}.
One way to access it is to generate a future video, track the interacting part, and lift its motion into 3D~\cite{dharmarajan2025dream2flow}, which makes every prediction wait for a full video to be rendered and tracked.
Recent work shows that internal video representations can also support motion prediction without rendering future frames~\cite{ding2026dreamtraj,bharadhwaj2026motionforesight}.
These readouts, however, still depend on externally specified query regions, such as points or masks, rather than regions identified by the video model itself.
This motivates a core question: \emph{how can we efficiently access the dynamics learned by video models?}

Our answer is to use \emph{the future as a query}.
In a video diffusion transformer, the future tokens start as noise and attend to the observed frame to decide how to denoise.
This interaction is available in the first forward pass, before any future frame has been generated, so reading it requires no video generation.
We process the observed frame and the future tokens jointly under the language instruction, and read the attention from future tokens to the observation as a spatial feature.
The resulting \emph{future-attention map} records where the future tokens draw information from the current scene.
The query operation takes place inside the pretrained video transformer and requires no external query.

The future-attention map is defined on the observed image grid, which ties it directly to geometry.
Therefore, we fuse this map with observed-frame features at each grid location, combining scene content and future-attention cues for trajectory decoding.
We instantiate this approach in \method, a World Motion Model whose decoder predicts a heatmap and depth map for each affordance waypoint, with contact represented as the first waypoint.
Observed depth supplies geometric context and metric scale. 
Each future waypoint receives its own depth prediction, because a moving point need not stay on the surface seen in the first frame.
Camera intrinsics then lift the decoded waypoints into a metric 3D trajectory.
We jointly train the decoder and the DiT's LoRA adapters~\cite{hu2022lora} using heatmap, depth, and 3D losses derived from annotated trajectories, without a video-generation objective.

We evaluate \method across seven test sets spanning scanned scenes, real robot observations, and simulated interactions.
It lowers the absolute average displacement error to 13.8\,cm, against 24.7\,cm for AFUN~\cite{wang2026afun} and 27.4\,cm for 3D-HAMSTER~\cite{hwang2026hamster3d}, while training on about $1/23$ as many trajectory samples as 3D-HAMSTER.
Each prediction takes 0.352\,s, compared with 3.91\,s for 3D-HAMSTER and 661\,s for Dream2Flow~\cite{dharmarajan2025dream2flow}.

In summary, we make the following contributions:
\begin{itemize}
  \item A future-as-query readout that aggregates future-to-observed attention and fuses it with observed-frame features on the image grid, using a single video-transformer forward pass.
  \item A pixel-aligned decoder, trained with joint heatmap, depth and 3D losses, that predicts a heatmap and a depth map for each waypoint and lifts them into metric 3D.

\end{itemize}

%% file: sec/2_related_anpei.tex
\section{Related Work} 
\label{sec:related}

\input{figures/pipeline}

\paragraph{Contact and Motion Prediction.}
Affordance prediction connects where an interaction begins with how the scene changes afterward.
Early methods learn these predictions from interaction with simulated articulated objects~\cite{mo2021where2act,wu2022vatmart,eisner2022flowbot3d}, while later methods learn more general interaction from human videos, first in the 2D image plane~\cite{bahl2023vrb,liu2022joint,bharadhwaj2024track2act} and then in metric 3D to resolve its depth ambiguity~\cite{yuan2024generalflow,chen2025vidbot,yoshida2025egotraj,lee2025tracegen}.
Beyond task-specific motion predictors, World Motion Models (WMM)~\cite{lei2026wmm} represent scene entities through collections of SE(3) trajectories and learn a diffusion sequence model over them.
For contact-and-motion prediction, several methods localize the contact separately and predict the trajectory relative to it~\cite{chen2025vidbot,wang2026afun,oh2026vlaff}.
For instance, AFUN~\cite{wang2026afun} segments the target part and anchors the trajectory at its depth centroid.
Instead, \method predicts the contact as the first waypoint of the trajectory, so contact and motion are learned jointly in the same metric 3D space.

\paragraph{Vision-Language Models for Trajectory Prediction.}
Vision-language models provide semantic representations that connect instructions to objects and locations.
Their spatial outputs include affordance points~\cite{yuan2024robopoint}, image-plane traces~\cite{li2025hamster,lee2025molmoact,ji2025robobrain,team2025robobrain2}, and 3D trajectories obtained through multi-view lifting~\cite{huang2026threedway} or direct coordinate prediction~\cite{hwang2026hamster3d,zhou2025robotracer,tan2026robobrain25}.
Beyond coordinate generation, MolmoMotion~\cite{zhang2026molmomotion} conditions trajectory prediction on visual features at supplied query points, while $\mu_0$~\cite{lee2026mu0} combines a vision-language backbone with a trace expert to forecast interaction-point trajectories.

These methods use semantic representations from vision-language models to predict point trajectories.
Our work investigates a complementary source of predictive features: the internal computation of a video generator pretrained to model how scenes evolve.
We adapt this computation through trajectory supervision and read its features on the observed image grid.

\paragraph{Video Priors for Interaction Forecasting.}
Video models provide learned dynamics that can be accessed through generated frames or internal representations.
UniPi~\cite{du2023unipi} converts generated videos into actions through inverse dynamics.
Gen2Act~\cite{bharadhwaj2024gen2act}, Dream2Flow~\cite{dharmarajan2025dream2flow}, and NovaFlow~\cite{li2025novaflow} extract tracks or flow from generated videos to guide manipulation.
These approaches expose predicted motion through pixels, requiring video sampling followed by motion extraction.
More direct interfaces avoid rendering future frames.
Video diffusion transformers already encode cross-frame correspondence in their attention~\cite{difftrack}, and adapted video models produce dense tracks~\cite{nam2026trackcraft3r,track4d,pointprompting,gensight,genception}.
Predictive video representations also support action prediction~\cite{hu2024vpp,wen2024vidman,kim2026cosmospolicy,li2026lingbotva}, and world models further train motion targets such as 3D flow, point trajectories and scene flow jointly with video or action prediction~\cite{yuan2026fastwam, 3dflowaction,wang2026mowam,mtwam,lamp,4dwam,dido}.
These predictive video representations can also provide motion cues for trajectory prediction. Closely related to our approach,
DreamTraj~\cite{ding2026dreamtraj} reads attention tracks from an intermediate denoising step of a frozen image-to-video model, and MotionForesight~\cite{bharadhwaj2026motionforesight} forecasts object-point trajectories from an observed video prefix.
Both, however, rely on query regions specified outside the video model, such as object patches from a detector and segmenter~\cite{liu2024groundingdino,ravi2025sam2} or given query points.
\method instead uses the future tokens as queries over the whole observed image grid to decode contact and metric 3D trajectories.

%% file: figures/pipeline.tex
\begin{figure*}[!t]
  \centering
  \includegraphics[width=\linewidth]{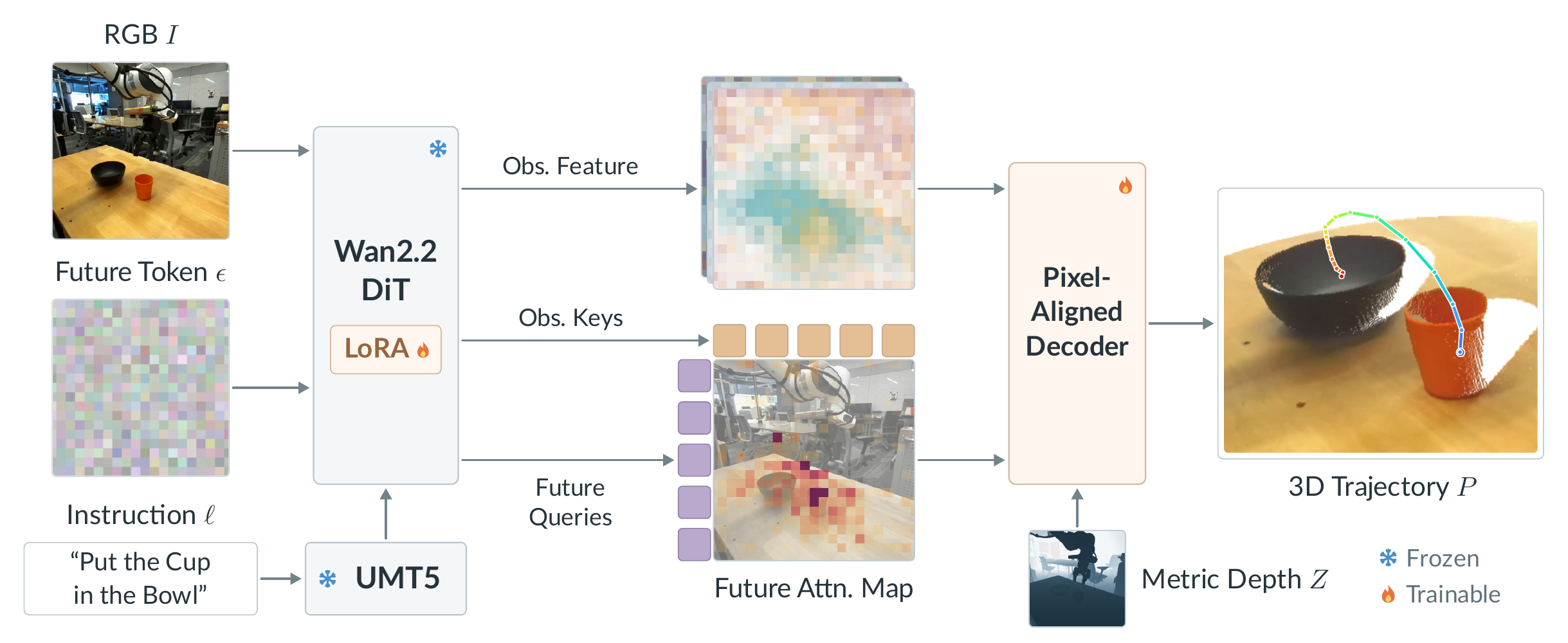}
  \caption{\textbf{Method overview.}
  Given image $I$ and instruction $\ell$, \method processes the observed latent and noise-initialized future tokens $\boldsymbol\epsilon$ in one DiT forward pass, without generating future images.
Observed-frame features provide instruction-conditioned content, while future-attention maps show where future tokens draw information from the observed scene.
  The pixel-aligned decoder combines both signals with metric depth $Z$ to predict a 3D trajectory $P$ starting at contact (\cref{fig:decoder}).
  }
  \label{fig:pipeline}
\end{figure*}

%% file: sec/3_method_anpei.tex
\section{AMoMo}
\label{sec:method}

Given an RGB image $I$ and a language instruction $\ell$, \method predicts a trajectory $P=(\mathbf p_1,\ldots,\mathbf p_N)$ in the camera frame of $I$.
The first waypoint specifies contact, and the remaining waypoints describe its subsequent motion.
Metric depth $Z$ and camera intrinsics $K$ support geometric decoding.
An optional contact pixel $\mathbf u_{\mathrm c}$ can specify where the interaction begins.

We use future tokens to query the observed scene and read their interaction on the observed image grid (\cref{fig:pipeline,sec:method:readout}).
This spatial readout is decoded into waypoint locations and depths, which camera geometry lifts into 3D (\cref{sec:method:decoder}).
Trajectory supervision trains the readout for contact and motion prediction (\cref{sec:method:training}).

\subsection{Using the Future as a Query}
\label{sec:method:readout}
\label{sec:method:query}

To predict contact and subsequent motion, we seek features that connect locations in the observed scene to the model's prediction of the instructed future.
Video denoising provides an interface to this relationship: future tokens use self-attention to gather information from the observation.
The corresponding weights expose where this predictive computation reads from the current image, motivating their use as spatial cues alongside observed-frame features.
We extract these cues in the first denoising pass, before a future video has been generated.

Concretely, the video VAE encodes $I$ into the observed latent $\mathbf x$, and we append one future latent frame whose tokens are initialized with pure noise $\boldsymbol\epsilon$.
We process $\mathbf x$ and these future tokens jointly in one forward pass of the pretrained diffusion transformer (DiT).
The DiT's flow-matching schedule interpolates linearly from clean latents at $t=0$ to pure noise at $t=1$; the future tokens enter at $t=1$ and the observed tokens at $t=0$.
The instruction $\ell$ enters through cross-attention.

Within this pass, each DiT block projects observed and future token features into queries, keys, and values.
For one attention head in block $b$, let $\mathbf q_{\mathrm{fut},i}^{(b)}$ be the query of future token $i$ and $\mathbf k_{\mathrm{obs},j}^{(b)}$ the key of observed token $j$, including the backbone's normalization and positional encoding.
We absorb the standard attention scaling into the query vectors.
The corresponding future-to-observed attention weight is
\begin{equation}
A_{ij}^{(b)} =
\frac{
\exp\left[
\left(\mathbf{q}_{\mathrm{fut},i}^{(b)}\right)^\top
\mathbf{k}_{\mathrm{obs},j}^{(b)}
\right]
}{
\sum_r \exp\left[
\left(\mathbf{q}_{\mathrm{fut},i}^{(b)}\right)^\top
\mathbf{k}_r^{(b)}
\right]
}
\label{eq:attention}
\end{equation}
where $r$ ranges over all observed and future tokens.
For future token $i$, $A_{ij}^{(b)}$ weights the observed value at location $j$ in that token's attention update.
The queries of future tokens come from the features at block $b$; $\boldsymbol\epsilon$ supplies only their input initialization.

Because the trajectory must be grounded in the observed scene, we retain the observed index $j$ and average over attention heads and future tokens.
The resulting values $A_j^{(b)}$ form a map on the current image grid, which we call the \emph{future-attention map}; it records where future tokens draw information from the scene.

This map tells the decoder where to look but not what lies there; to ground the instruction, the decoder also needs the scene content at each location.
We therefore read the observed-frame features from the same forward pass.
Let $\mathbf h_j^{(b)}$ denote the feature of observed token $j$ after DiT block $b$, conditioned on $\ell$ through text cross-attention.

Following DPT's multi-stage readout~\cite{ranftl2021dpt}, we extract both signals from three blocks at different depths, denoted by $\mathcal B$.
At each observed location $j$, we concatenate the observed-frame features and future-attention maps from all selected blocks along the channel dimension:
\begin{equation}
  \mathbf F_j=\operatorname{Concat}_{b\in\mathcal B}
  \bigl[\mathbf h_j^{(b)},\,A_j^{(b)}\bigr]
  \label{eq:fusion}
\end{equation}
The resulting grid $\mathbf F$ preserves the spatial alignment of both signals and provides the decoder with features from different DiT layers.

\input{tables/sota}

\subsection{Trajectory Decoding}
\label{sec:method:decoder}
\label{sec:method:representation}

The feature map $\mathbf F$ combines scene content with future-to-observed attention cues.
To connect this grid to the trajectory $P$, we represent its $N$ waypoints by $N$ pairs of pixel-aligned maps: a normalized heatmap $H_n$ over the projected location of waypoint $\mathbf p_n$, and a log-depth map $D_n$ specifying its depth at each candidate location.

\input{figures/decoder}

We decode the image location as the heatmap-weighted mean of all pixel centres~\cite{Sun_2018_ECCV}.
Each $H_n$ assigns nonnegative weights that sum to one, giving greater influence to pixels with higher weights.
We use the same weights to average the log-depth map, exponentiate to obtain depth, and back-project through $K$:
\begin{equation}
\begin{gathered}
\mathbf{u}_n = \sum_{\mathbf{u}} H_n(\mathbf{u}) \mathbf{u},
\quad
z_n = \exp\left(\sum_{\mathbf{u}} H_n(\mathbf{u}) D_n(\mathbf{u})\right) \\
\mathbf{p}_n = z_n K^{-1}(\mathbf{u}_n^\top, 1)^\top
\end{gathered}
\label{eq:lift}
\end{equation}
Here, $\mathbf u$ ranges over image pixel centres, and $z_n$ is the exponentiated expected log depth.
This differentiable readout allows the metric trajectory loss to propagate gradients through the heatmap and depth predictions.
We apply the same decoding procedure to the contact point and subsequent waypoints. 
To handle waypoints that leave the frame, the decoder also predicts an offset to $\mathbf u_n$, averaged under the same heatmap (see the supplementary material).

To predict these maps, two convolutional branches upsample $\mathbf F$ into heatmaps and log-depth maps at image resolution (\cref{fig:decoder}).
Skip features from the observed latent $\mathbf x$ and image $I$ restore finer spatial detail, while depth $Z$ provides geometric context and metric scale.
Depth and intrinsics may be supplied externally or estimated when unavailable~\cite{wang2025moge2, lin2025depth}.
Both are used exclusively by the decoder and are not provided as inputs to the video DiT.

An optional contact pixel $\mathbf u_{\mathrm c}$ conditions the decoder through its Gaussian encoding and zero-initialized residual branches, which contribute no residual when contact is absent.
Its depth is still predicted, so one model serves both contact settings, with and without contact input.

\subsection{Training}
\label{sec:method:training}

We train \method to read trajectories from the video model using ground-truth 3D trajectories $P^\ast$, without a future-video reconstruction objective.
Each trajectory supervises both the waypoint maps and the decoded 3D points through
$\mathcal L=\mathcal L_{\mathrm{heat}}+\mathcal L_{\mathrm{depth}}+\mathcal L_{\mathrm{3D}}$.
All terms are weighted equally.

To supervise the maps, we project each annotated waypoint using its camera calibration and centre a normalized Gaussian $H_n^\ast$ at the resulting pixel.
The heatmap loss averages $\mathrm{KL}(H_n^\ast\|H_n)$ over waypoints.
The depth loss reads each log-depth map under the target heatmap instead of the predicted one,
$\mathcal L_{\mathrm{depth}}=\frac1N\sum_{n}\bigl|\sum_{\mathbf u}H_n^\ast(\mathbf u)D_n(\mathbf u)-\log z_n^\ast\bigr|$,
where $z_n^\ast$ is the annotated camera-frame depth of waypoint $n$.
This decouples depth supervision from heatmap localization, allowing $D_n$ to learn from the target location even when $H_n$ is inaccurate.
Importantly, the target depth corresponds to the moving waypoint, which may differ from the input depth $Z$ at the same image location.

The 3D loss supervises the trajectory decoded by \cref{eq:lift}, combining waypoint error with net-displacement and path-length errors:
\begin{equation}
\begin{aligned}
  \mathcal L_{\mathrm{3D}}
  ={}&\frac1N\sum_{n=1}^{N}\|\mathbf p_n-\mathbf p_n^\ast\|_2\\
  &+\|\Delta\mathbf p-\Delta\mathbf p^\ast\|_2
  +\big|\operatorname{len}(P)-\operatorname{len}(P^\ast)\big|
\end{aligned}
  \label{eq:loss3d}
\end{equation}
where $\Delta\mathbf p=\mathbf p_N-\mathbf p_1$ and
$\operatorname{len}(P)=\sum_{n=2}^{N}\|\mathbf p_n-\mathbf p_{n-1}\|_2$.
The waypoint term constrains absolute 3D positions, while the displacement term captures net motion and the path-length term further constrains the cumulative motion along the trajectory. 

We jointly optimize the decoder and the DiT LoRA adapters, keeping the pretrained backbone, VAE and text encoder frozen.
During both training and inference, the future tokens enter the DiT at the maximum noise level $t=1$, while the observed tokens enter at $t=0$.
During training, we resample the noise $\boldsymbol\epsilon$ of the future tokens and provide the ground-truth contact pixel for half of the samples.
At inference, we sample $\boldsymbol\epsilon$ once and decode the trajectory from a single DiT forward pass; geometry estimation, when needed, is an additional stage.

%% file: tables/sota.tex
\begin{table*}[!t]
  \centering
  \caption{\textbf{Quantitative evaluation of affordance motion prediction and inference time.}
  Methods are evaluated on AFUN-eval, the robot test sets, and LIBERO, without and with ground-truth contact-point input.
  ADE (average displacement error) and FDE (final displacement error) are reported in cm; subscripts a and r denote absolute and start-relative errors.
  With a contact input, the baselines receive the ground-truth 3D contact, so their absolute and relative errors coincide; \method receives only its pixel.
  AFUN-eval, Robot test sets and All are equal-weight averages over their constituent test sets.
  Best in \textbf{bold}, second \underline{underlined}.
  }
  \label{tab:sota}
  \small
  \setlength{\tabcolsep}{1pt}
  \begin{tabular}{@{}l@{\hspace{6pt}}cccc@{\hspace{6pt}}cccc@{\hspace{6pt}}cccc@{\hspace{6pt}}cccc@{\hspace{6pt}}c@{}}
    \toprule
     & \multicolumn{4}{c}{AFUN-eval} & \multicolumn{4}{c}{Robot test sets} & \multicolumn{4}{c}{LIBERO} & \multicolumn{4}{c}{All} & \multirow{2}{*}[-3.2pt]{\shortstack{Inference\\time (s)}} \\
    \cmidrule(lr){2-5}\cmidrule(lr){6-9}\cmidrule(lr){10-13}\cmidrule(l){14-17}
    Method & ADE\textsubscript{a} & FDE\textsubscript{a} & ADE\textsubscript{r} & FDE\textsubscript{r} & ADE\textsubscript{a} & FDE\textsubscript{a} & ADE\textsubscript{r} & FDE\textsubscript{r} & ADE\textsubscript{a} & FDE\textsubscript{a} & ADE\textsubscript{r} & FDE\textsubscript{r} & ADE\textsubscript{a} & FDE\textsubscript{a} & ADE\textsubscript{r} & FDE\textsubscript{r} & \\
    \midrule
    \multicolumn{18}{@{}l}{\textit{Without contact-point input}} \\
    Dream2Flow~\cite{dharmarajan2025dream2flow} & 40.1 & 47.5 & 19.9 & 34.7 & 31.4 & 36.1 & 22.3 & 32.3 & 33.1 & 36.5 & 22.3 & 34.5 & 35.4 & 41.0 & 21.2 & 33.7 & 661 \\
    AFUN~\cite{wang2026afun} & \underline{22.5} & \underline{28.1} & \underline{12.0} & \underline{20.4} & 28.2 & 30.9 & 19.1 & 30.7 & \underline{21.1} & \underline{26.4} & 18.6 & 32.4 & \underline{24.7} & \underline{29.1} & 16.0 & 26.5 & \underline{0.380} \\
    3D-HAMSTER~\cite{hwang2026hamster3d} & 40.9 & 46.7 & 16.6 & 28.7 & \underline{13.8} & \underline{13.4} & \underline{11.4} & \underline{15.1} & 27.7 & 30.1 & \underline{16.8} & \underline{27.7} & 27.4 & 30.1 & \underline{14.4} & \underline{22.7} & 3.91 \\
    RoboTracer~\cite{zhou2025robotracer} & 51.5 & 56.4 & 18.0 & 31.7 & 27.6 & 25.7 & 32.5 & 36.2 & 33.7 & 31.9 & 23.2 & 30.2 & 38.7 & 39.7 & 25.0 & 33.4 & 3.05 \\
    \method & \textbf{18.5} & \textbf{21.6} & \textbf{9.9} & \textbf{16.8} & \textbf{8.3} & \textbf{8.7} & \textbf{6.9} & \textbf{9.0} & \textbf{16.3} & \textbf{13.1} & \textbf{13.4} & \textbf{22.4} & \textbf{13.8} & \textbf{14.8} & \textbf{9.1} & \textbf{14.3} & \textbf{0.352} \\
    \midrule
    \multicolumn{18}{@{}l}{\textit{With ground-truth contact-point input}} \\
    Dream2Flow~\cite{dharmarajan2025dream2flow} & 20.4 & 35.7 & 20.4 & 35.7 & 21.8 & 31.6 & 21.8 & 31.6 & 21.3 & 33.0 & 21.3 & 33.0 & 21.1 & 33.6 & 21.1 & 33.6 & 661 \\
    General Flow~\cite{yuan2024generalflow} & \underline{15.9} & \underline{31.4} & \underline{15.9} & \underline{31.4} & \underline{21.0} & \underline{31.2} & \underline{21.0} & \underline{31.2} & 18.6 & \underline{31.0} & 18.6 & \underline{31.0} & \underline{18.5} & \underline{31.2} & \underline{18.5} & \underline{31.2} & \textbf{0.0174} \\
    MolmoMotion~\cite{zhang2026molmomotion} & 22.6 & 43.1 & 22.6 & 43.1 & 21.8 & 35.1 & 21.8 & 35.1 & \underline{17.9} & 34.3 & \underline{17.9} & 34.3 & 21.6 & 38.4 & 21.6 & 38.4 & 81.9 \\
    \method & \textbf{12.3} & \textbf{17.5} & \textbf{10.1} & \textbf{16.4} & \textbf{7.2} & \textbf{8.5} & \textbf{6.4} & \textbf{8.2} & \textbf{11.7} & \textbf{16.0} & \textbf{10.2} & \textbf{15.3} & \textbf{10.0} & \textbf{13.4} & \textbf{8.5} & \textbf{12.7} & \underline{0.338} \\
    \bottomrule
  \end{tabular}
\end{table*}

%% file: figures/decoder.tex
\begin{figure}[t]
  \centering
  \includegraphics[width=\linewidth]{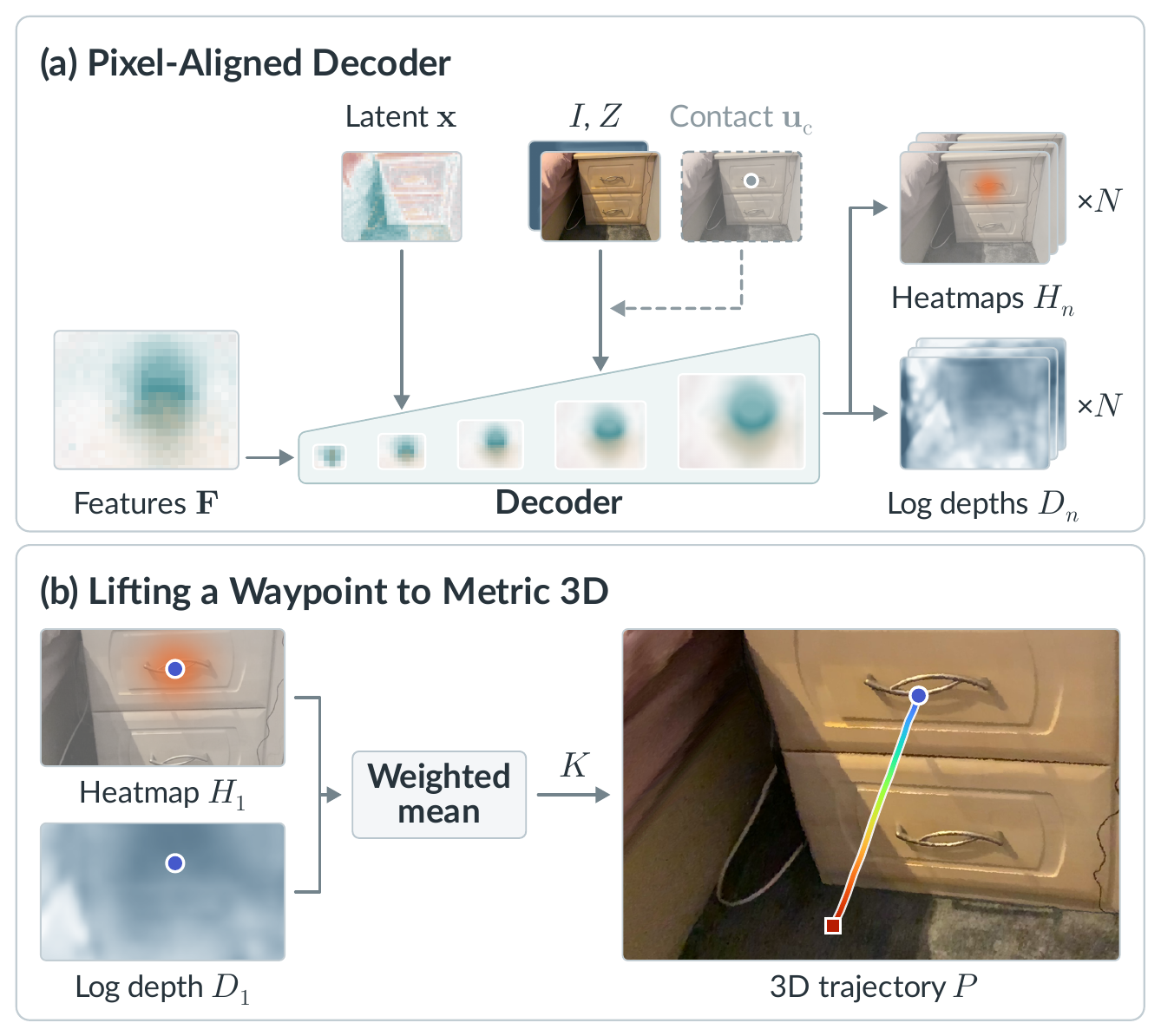}
  \caption{\textbf{Pixel-aligned trajectory decoding.}
(a) The decoder upsamples the grid-aligned feature $\mathbf F$ to image resolution and predicts a heatmap $H_n$ and a log-depth map $D_n$ for each waypoint.
It takes skip inputs from the observed latent $\mathbf x$, the image $I$ and the depth $Z$, and an optional contact $\mathbf u_{\mathrm c}$.
(b) Heatmap-weighted averaging yields each waypoint's image location and depth, which are used with camera intrinsics $K$ to recover its 3D trajectory $P$. 
}
  \label{fig:decoder}
\end{figure}

%% file: sec/4_experiments.tex
\section{Experiments}
\label{sec:exp}

\setcounter{topnumber}{1}

We compare \method with existing methods in terms of trajectory accuracy and inference time (\cref{sec:exp:sota}).
We evaluate trajectory accuracy across seven test sets, with and without a given contact point.
We then identify which components the gains come from and whether they depend on our additional training data (\cref{sec:exp:ablation}), and finally examine predictions under ambiguous instructions.

\input{figures/qualitative}

\subsection{Setup}
\label{sec:exp:setup}

\paragraph{Datasets.}
We train on the 3D trajectory annotations released with AFUN~\cite{wang2026afun}, most of which come from scanned indoor scenes.
To diversify the training data, we add trajectories constructed from three robot datasets: the real-world DROID~\cite{khazatsky2024droid} and the simulated MolmoSpaces~\cite{kim2026molmospaces} and InternData-M1~\cite{internmanip2025}.
The robot datasets contribute 49,814 of the 94,563 training samples, with the remaining 44,749 from AFUN.
We evaluate on 2,976 samples from seven test sets: the three subsets of AFUN-eval, namely AFUN-test, SceneFun3D~\cite{delitzas2024scenefun3d} and RoboMIND2~\cite{hou2025robomind2}; the test splits of the three robot datasets; and 800 demonstrations sampled from all tasks of LIBERO~\cite{liu2023libero}, a dataset excluded from our training.
Every test set provides metric depth and camera intrinsics, rendered for the simulated datasets and measured by depth sensors or stereo for the real ones; all methods that use depth receive the same maps.

\paragraph{Baselines and input settings.}
We distinguish joint contact and motion prediction from prediction with a supplied contact.
\emph{Without contact input}, \method predicts the start and subsequent waypoints jointly.
We compare with AFUN~\cite{wang2026afun}, 3D-HAMSTER~\cite{hwang2026hamster3d}, and RoboTracer~\cite{zhou2025robotracer,tan2026robobrain25}, which also localize the target themselves, and Dream2Flow~\cite{dharmarajan2025dream2flow}, which uses the centroid of its predicted object mask as the query.
\emph{With contact input}, General Flow~\cite{yuan2024generalflow}, MolmoMotion~\cite{zhang2026molmomotion}, and Dream2Flow receive the ground-truth 3D contact $\mathbf p_1^\ast$.
\method receives only its 2D projection $\mathbf u_{\mathrm c}$.
For Dream2Flow, the contact initializes tracking in a video generated by Wan2.2-TI2V-5B, and depth lifts the resulting track to 3D.

\paragraph{Metrics.}
We report average displacement error (ADE) and final displacement error (FDE)~\cite{liu2022joint,yuan2024generalflow} in centimetres; lower is better. Absolute errors (ADE\textsubscript{a} and FDE\textsubscript{a}) compare predicted and ground-truth waypoints in the observed camera frame. Relative errors (ADE\textsubscript{r} and FDE\textsubscript{r}) compare them after shifting the predicted trajectory so that its start point aligns with the ground-truth start point, measuring the displacement sequence after removing this constant offset.
The main comparison and ablations use $N=16$ waypoints obtained by linear interpolation at uniformly spaced point indices. 
In \cref{tab:sota}, domain-group scores average their constituent test sets equally, and the overall score averages all seven test sets equally.

\paragraph{Implementation details.}
We use Wan2.2-TI2V-5B~\cite{wan2025}, with a 30-block DiT and a frozen UMT5 text encoder~\cite{chung2023unimax}, and extract readouts from three blocks $\mathcal{B}=\{10,20,30\}$. 
We append a single future latent frame, which shares the token grid of the observed latent frame.
Rank-32 LoRA adapters in the DiT's layers are trained jointly with a decoder initialized from scratch. Training uses AdamW~\cite{loshchilov2019adamw} with a batch size of 64, learning rates of $8\times10^{-4}$ for the decoder and $2.8\times10^{-4}$ for the adapters, and a 10k-step cosine schedule.

\subsection{Contact and Motion Prediction}
\label{sec:exp:sota}

\paragraph{Without contact-point input.}
\method has the lowest average absolute and relative trajectory errors in each domain group of \cref{tab:sota}, including LIBERO, which is outside its training data.
Across all seven test sets, it reduces ADE\textsubscript{a} from AFUN's 24.7 to 13.8\,cm; its lower start-relative errors show that the gain extends to motion after the contact offset is removed.
The qualitative examples show both contact localization and subsequent motion (\cref{fig:qualitative}).
Some instructions are shortened in the figures for readability; inference uses the original instructions.
In (b), \method selects the instructed salt shaker while both baselines contact a neighbouring object.
In (a,d), it carries the paper towards the bin and the drum towards the book, while the baselines either start away from the object or fail to reach the destination.
In (c), it follows the door-closing direction.

\paragraph{With contact-point input.}
\method also has the lowest average errors in the given-contact comparison, and the gains persist on LIBERO (\cref{tab:sota}).
Its relative errors are less than half those of General Flow, and even without a contact input they remain lower than those of General Flow and MolmoMotion.

Averaged over all seven test sets, the contact input lowers FDE\textsubscript{r} from 14.3 to 12.7\,cm, so it improves the motion itself and not only its placement.
The contact helps most when the target part occupies only a small region of the image (\cref{fig:contact-input}).
Without it, \method starts on a nearby part in (a) or at an offset contact position in (b).

\input{figures/ablation_qualitative}

\paragraph{Inference efficiency.}
We measure the mean latency per request on a single RTX 4090 GPU after warm-up, excluding depth estimation (\cref{tab:sota}).
\method takes 0.352\,s, compared with 3.91\,s for 3D-HAMSTER and 661\,s for Dream2Flow.
Its trajectory is decoded from one video-transformer forward pass, avoiding the future-video generation and tracking stages used by Dream2Flow.

\subsection{Ablations and Analysis}
\label{sec:exp:ablation}
\input{tables/ablation}

We ablate the architecture, training objective of \method, and compare it with AFUN under the same training data, all without a contact-point input (\cref{tab:ablation}).
Architectural variants are evaluated on LIBERO, which lies outside the training data.

\paragraph{Trajectory representation.}
Replacing heatmap-and-depth prediction with direct 3D regression raises all four errors on LIBERO (\cref{tab:ablation}(a)), most of all at the endpoint: FDE\textsubscript{a} grows from 13.1 to 22.8\,cm, ADE\textsubscript{a} from 16.3 to 22.6\,cm, and the start-relative ADE\textsubscript{r} and FDE\textsubscript{r} from 13.4 to 16.7\,cm and from 22.4 to 28.9\,cm.
Our decoder predicts waypoint heatmaps and depths on the observed image grid before lifting them to 3D, whereas the regressor directly outputs camera-frame coordinates.
Dense outputs with per-location supervision remain aligned with the spatial structure of the video model's features, while direct regression discards this structure and thus fails to exploit the video prior.

\paragraph{Future-token readout.}
To test whether \emph{the future as a query} is needed, we remove the future tokens and replace future-to-observed attention with observed-token self-attention.
On LIBERO, ADE\textsubscript{a} increases from 16.3 to 19.3\,cm and FDE\textsubscript{r} from 22.4 to 26.9\,cm (\cref{tab:ablation}(a)).
The qualitative comparison illustrates missed destinations in (a,b,d) and a shorter path in (c) (\cref{fig:ablation-qualitative}).
Both variants start on the correct part but differ in the motion that follows: without future tokens, attention relates observed locations only to the current scene, so the readout still locates the part but carries less information about where it moves.

\paragraph{Training objective.}
World action models such as Fast-WAM~\cite{yuan2026fastwam} add a video-generation objective to training: the model learns to denoise future video jointly with its actions, and predicts only the actions at inference.
To test whether this objective benefits affordance motion, we train such a model with 3D trajectories in place of action sequences and compare it with \method, which is supervised by trajectories alone.
Since this strategy requires future video, we train both variants only on DROID, MolmoSpaces and InternData-M1 and evaluate them on the test splits of these three datasets, using the same training configuration as \method.
To keep the inputs identical, both variants omit the dense depth map and the contact input, and take metric scale from the observed depth at their predicted start.
\method achieves lower ADE\textsubscript{a}, FDE\textsubscript{a}, ADE\textsubscript{r}, and FDE\textsubscript{r} than joint video-and-trajectory training, reducing ADE\textsubscript{a} from 13.3 to 10.8\,cm (\cref{tab:ablation}(b)).
Our single-pass readout avoids iterative trajectory denoising, taking 0.352\,s instead of 1.09\,s per prediction.

\input{figures/ambiguity}
\paragraph{Training-data dependence.}
To test whether the additional robot data explains the advantage over AFUN, we train \method only on AFUN's released training split and evaluate it on AFUN-eval.
AFUN predicts control points of the dataset's B\'ezier curves, while \method predicts discrete waypoints.
Our variant still outperforms AFUN on all four trajectory metrics (\cref{tab:ablation}(c)).
\method also achieves lower trajectory errors than 3D-HAMSTER~\cite{hwang2026hamster3d}, which trains on about 23 times as many trajectory samples, on both in-domain and out-of-domain test sets.

\paragraph{Predictions under ambiguous instructions.}
Finally, we fix the image, contact pixel and instruction and vary only the noise of the future tokens (\cref{fig:ambiguity}).
When the instruction specifies the goal, as in \cref{fig:ambiguity}(a,c,d,f), trajectories from different noise samples differ only slightly and all reach the named destination.
When the instruction leaves the goal open, as in (b,e), changing only the noise input produces trajectories towards different bowls or different places on the table.
This requires no multi-step denoising: each prediction is a single forward pass, and the different outcomes are read out from the video model by varying only its noise input, suggesting that they reflect diversity learned during video pretraining.

%% file: figures/qualitative.tex
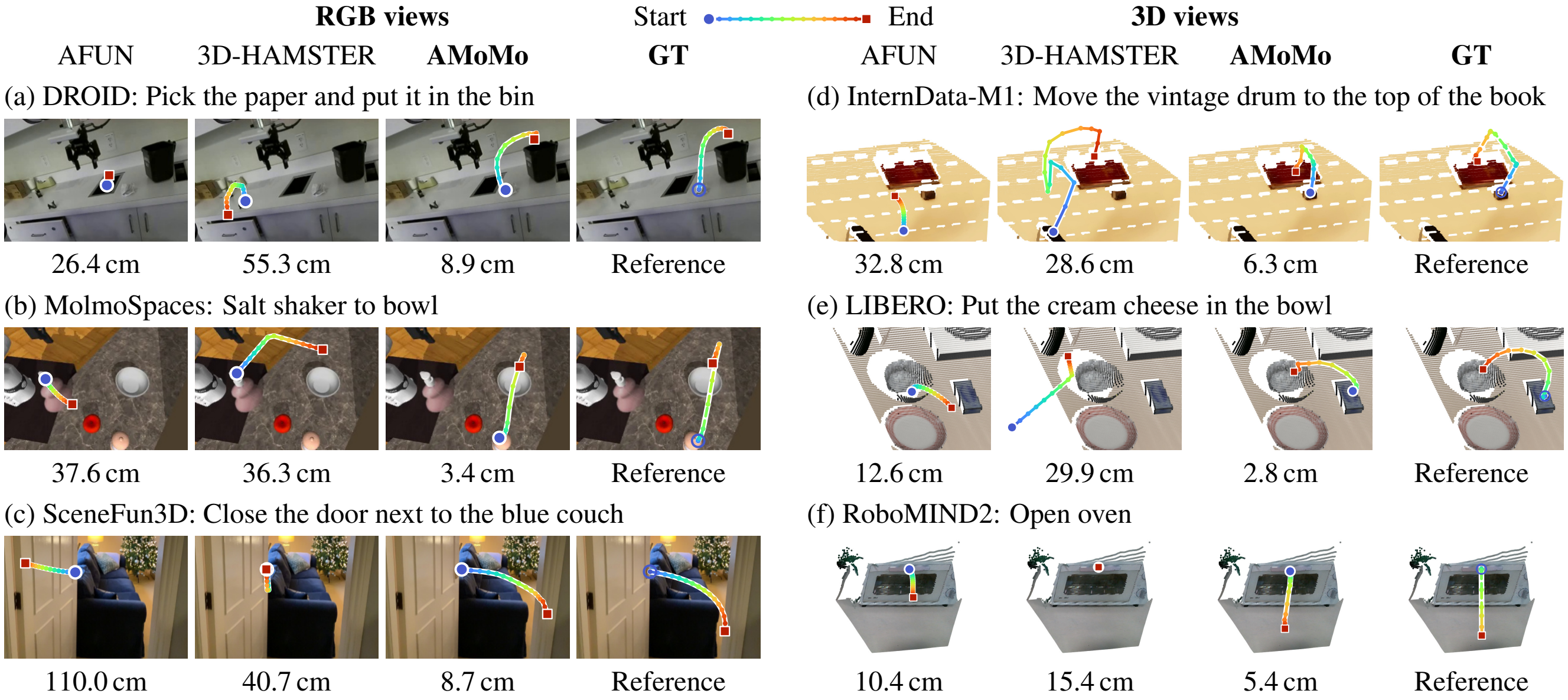
\begin{figure*}[t]
  \centering
  \makebox[\linewidth][c]{%
    \begin{minipage}{\linewidth}
      \input{fig/qualitative.tex}
    \end{minipage}%
  }
  \caption{\textbf{Qualitative comparison of contact and motion prediction.} We compare AFUN, 3D-HAMSTER, and \method without contact-point input. (a--c) show trajectories projected onto RGB images; (d--f) show them in 3D view. Circles mark contact points; squares mark trajectory endpoints. Trajectory colours run from blue (start) to red (end). Values report ADE\textsubscript{a} (absolute average displacement error) in cm. Instructions are abbreviated for display.
  }
  \label{fig:qualitative}
\end{figure*}

%% file: fig/qualitative.tex
\begingroup
\normalfont\small\color{black}
\setlength{\tabcolsep}{0pt}
\renewcommand{\arraystretch}{1}
\newcommand{\QualitativePanelWidth}{0.1176125\linewidth}
\newcommand{\QualitativeGap}{\noalign{\vskip2pt}}
\begin{tabular}{@{}c@{\hspace{0.00485\linewidth}}c@{\hspace{0.00485\linewidth}}c@{\hspace{0.00485\linewidth}}c@{\hspace{0.03\linewidth}}c@{\hspace{0.00485\linewidth}}c@{\hspace{0.00485\linewidth}}c@{\hspace{0.00485\linewidth}}c@{}}
\multicolumn{8}{@{}c@{}}{%
  \makebox[\linewidth][l]{%
    \rlap{\makebox[\linewidth][c]{\input{fig/trajectory_legend.tex}}}%
    \makebox[0.485\linewidth]{\textbf{RGB views}}%
    \hspace{0.03\linewidth}%
    \makebox[0.485\linewidth]{\textbf{3D views}}%
  }%
}\\[1.5pt]
\makebox[\QualitativePanelWidth]{AFUN} &
\makebox[\QualitativePanelWidth]{3D-HAMSTER} &
\makebox[\QualitativePanelWidth]{\textbf{\method}} &
\makebox[\QualitativePanelWidth]{\textbf{GT}} &
\makebox[\QualitativePanelWidth]{AFUN} &
\makebox[\QualitativePanelWidth]{3D-HAMSTER} &
\makebox[\QualitativePanelWidth]{\textbf{\method}} &
\makebox[\QualitativePanelWidth]{\textbf{GT}} \\
\QualitativeGap
\multicolumn{4}{@{}l@{\hspace{0.03\linewidth}}}{\parbox[t]{0.485\linewidth}{\raggedright\strut (a) DROID: Pick the paper and put it in the bin\strut}} &
\multicolumn{4}{@{}l@{}}{\parbox[t]{0.485\linewidth}{\raggedright\strut (d) InternData-M1: Move the vintage drum to the top of the book\strut}}\\[1pt]
\includegraphics[width=\QualitativePanelWidth]{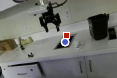} &
\includegraphics[width=\QualitativePanelWidth]{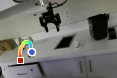} &
\includegraphics[width=\QualitativePanelWidth]{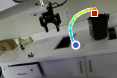} &
\includegraphics[width=\QualitativePanelWidth]{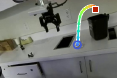} &
\includegraphics[width=\QualitativePanelWidth]{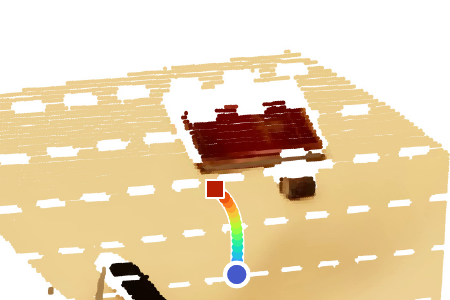} &
\includegraphics[width=\QualitativePanelWidth]{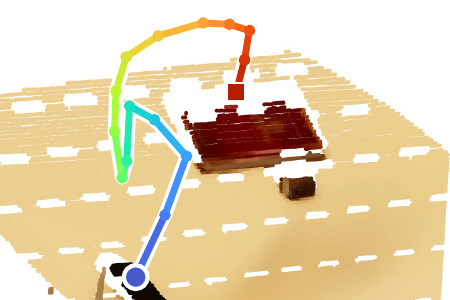} &
\includegraphics[width=\QualitativePanelWidth]{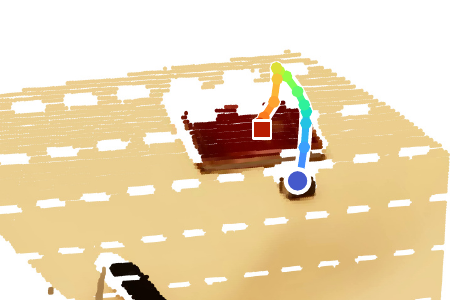} &
\includegraphics[width=\QualitativePanelWidth]{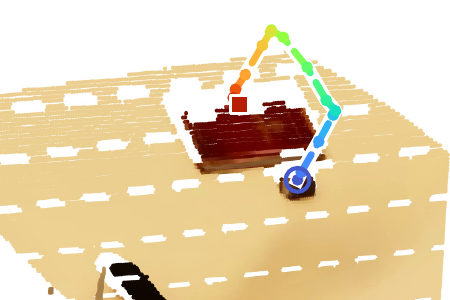} \\[-0.8pt]
26.4\,cm & 55.3\,cm & 8.9\,cm & Reference & 32.8\,cm & 28.6\,cm & 6.3\,cm & Reference \\
\QualitativeGap
\multicolumn{4}{@{}l@{\hspace{0.03\linewidth}}}{\parbox[t]{0.485\linewidth}{\raggedright\strut (b) MolmoSpaces: Salt shaker to bowl\strut}} &
\multicolumn{4}{@{}l@{}}{\parbox[t]{0.485\linewidth}{\raggedright\strut (e) LIBERO: Put the cream cheese in the bowl\strut}}\\[1pt]
\includegraphics[width=\QualitativePanelWidth]{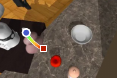} &
\includegraphics[width=\QualitativePanelWidth]{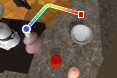} &
\includegraphics[width=\QualitativePanelWidth]{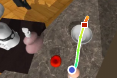} &
\includegraphics[width=\QualitativePanelWidth]{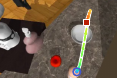} &
\includegraphics[width=\QualitativePanelWidth]{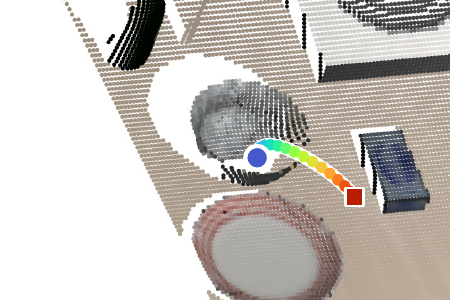} &
\includegraphics[width=\QualitativePanelWidth]{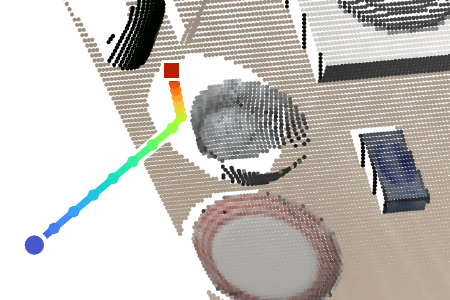} &
\includegraphics[width=\QualitativePanelWidth]{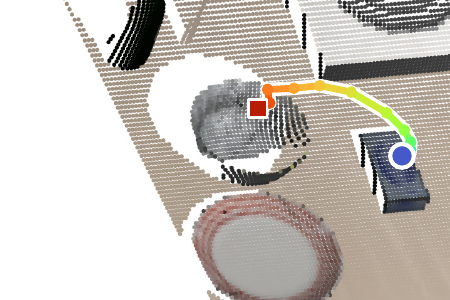} &
\includegraphics[width=\QualitativePanelWidth]{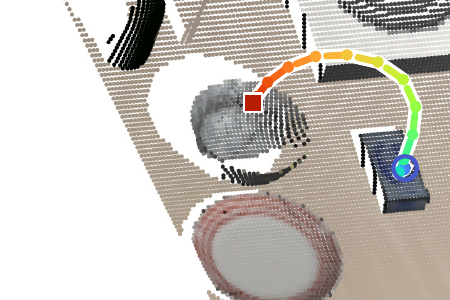} \\[-0.8pt]
37.6\,cm & 36.3\,cm & 3.4\,cm & Reference & 12.6\,cm & 29.9\,cm & 2.8\,cm & Reference \\
\QualitativeGap
\multicolumn{4}{@{}l@{\hspace{0.03\linewidth}}}{\parbox[t]{0.485\linewidth}{\raggedright\strut (c) SceneFun3D: Close the door next to the blue couch\strut}} &
\multicolumn{4}{@{}l@{}}{\parbox[t]{0.485\linewidth}{\raggedright\strut (f) RoboMIND2: Open oven\strut}}\\[1pt]
\includegraphics[width=\QualitativePanelWidth]{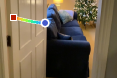} &
\includegraphics[width=\QualitativePanelWidth]{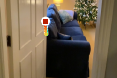} &
\includegraphics[width=\QualitativePanelWidth]{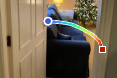} &
\includegraphics[width=\QualitativePanelWidth]{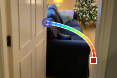} &
\includegraphics[width=\QualitativePanelWidth]{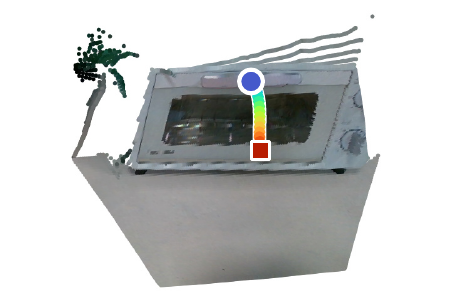} &
\includegraphics[width=\QualitativePanelWidth]{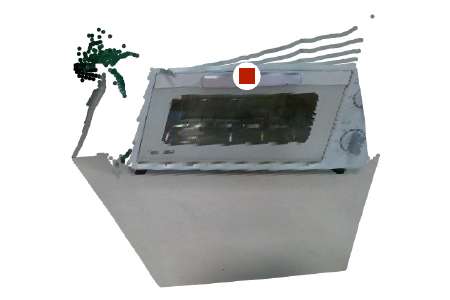} &
\includegraphics[width=\QualitativePanelWidth]{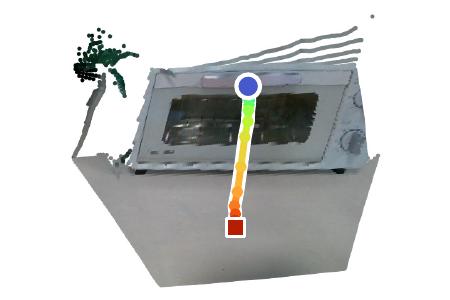} &
\includegraphics[width=\QualitativePanelWidth]{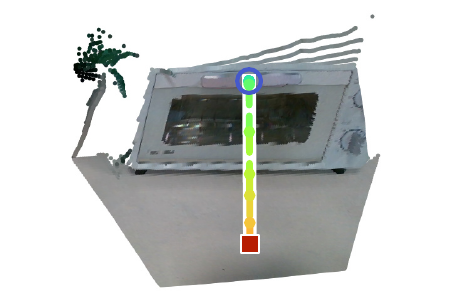} \\[-0.8pt]
110.0\,cm & 40.7\,cm & 8.7\,cm & Reference & 10.4\,cm & 15.4\,cm & 5.4\,cm & Reference \\
\end{tabular}
\endgroup

%% file: fig/trajectory_legend.tex
\begingroup\normalfont\small\color{black}%
Start\hspace{4pt}%
\raisebox{-2bp}{\includegraphics[width=56bp]{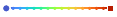}}%
\hspace{4pt}End%
\endgroup%

%% file: figures/ablation_qualitative.tex
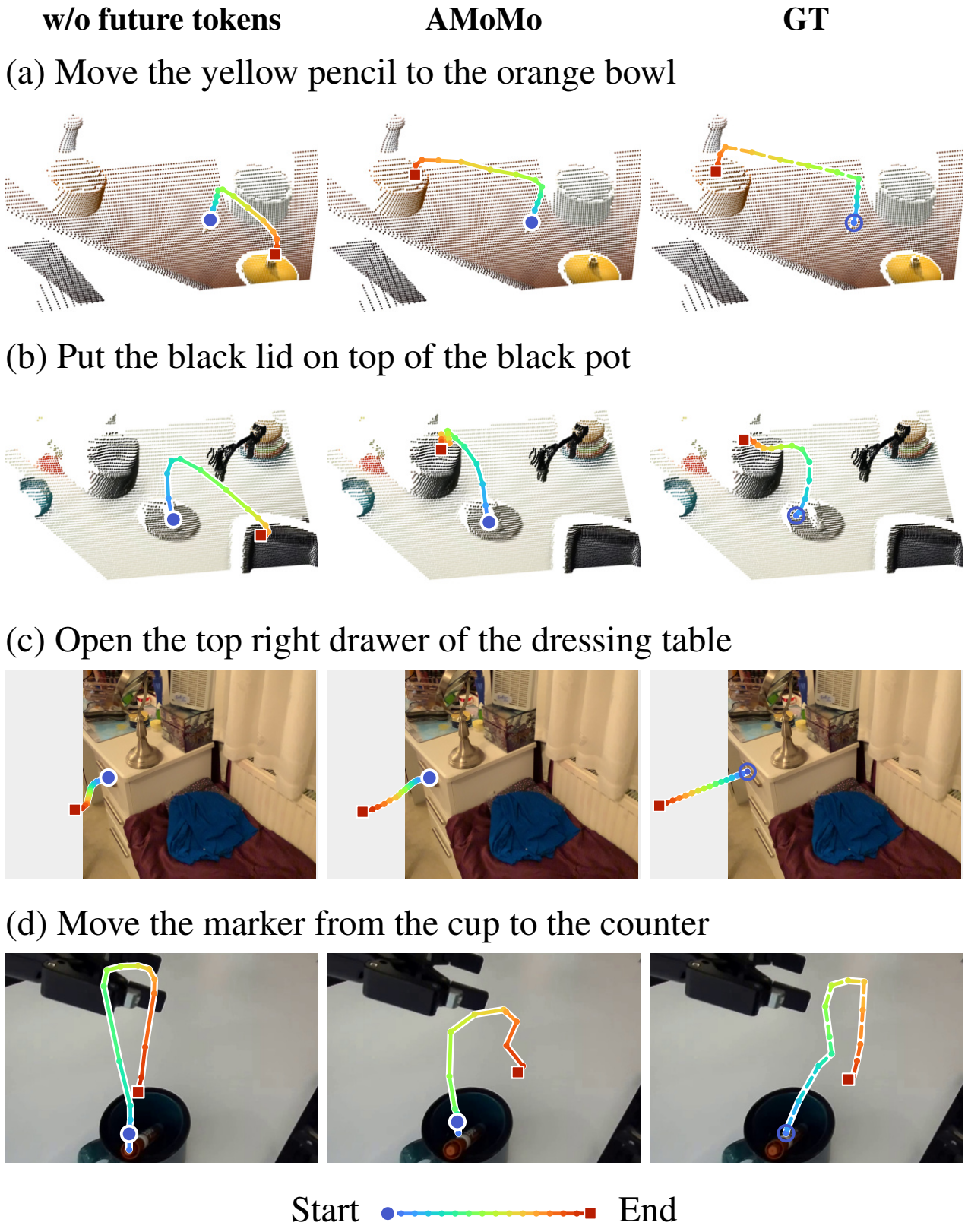
\begin{figure}[t]
  \centering
  \input{fig/ablation_qualitative.tex}
  \caption{\textbf{Qualitative ablation of future tokens.}
  We compare \method with its variant without future tokens.
  (a,b) show 3D trajectories in the point clouds of the observed scenes; (c,d) show projections onto RGB images.
  (c) shows that \method can predict trajectories that extend beyond the image frame (grey region).}
  \label{fig:ablation-qualitative}
\end{figure}

%% file: fig/ablation_qualitative.tex
\begingroup
\normalfont\normalsize\color{black}
\setlength{\tabcolsep}{0pt}
\renewcommand{\arraystretch}{1}
\newcommand{\AblationPanelWidth}{0.3266667\linewidth}
\begin{tabular}{@{}c@{\hspace{0.01\linewidth}}c@{\hspace{0.01\linewidth}}c@{}}
\parbox[b]{\AblationPanelWidth}{\centering\footnotesize\mbox{\textbf{w/o future tokens}}} &
\parbox[b]{\AblationPanelWidth}{\centering\footnotesize\textbf{AMoMo}} &
\parbox[b]{\AblationPanelWidth}{\centering\footnotesize\textbf{GT}} \\[1.5pt]
\multicolumn{3}{@{}l@{}}{\parbox[t]{\linewidth}{\raggedright\small\strut (a) Move the yellow pencil to the orange bowl\strut}}\\[1pt]
\includegraphics[width=\AblationPanelWidth]{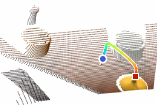} &
\includegraphics[width=\AblationPanelWidth]{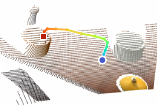} &
\includegraphics[width=\AblationPanelWidth]{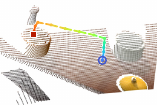} \\
\noalign{\vskip2pt}
\multicolumn{3}{@{}l@{}}{\parbox[t]{\linewidth}{\raggedright\small\strut (b) Put the black lid on top of the black pot\strut}}\\[1pt]
\includegraphics[width=\AblationPanelWidth]{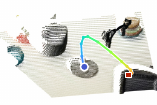} &
\includegraphics[width=\AblationPanelWidth]{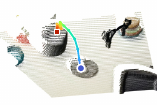} &
\includegraphics[width=\AblationPanelWidth]{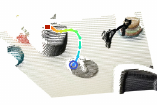} \\
\noalign{\vskip2pt}
\multicolumn{3}{@{}l@{}}{\parbox[t]{\linewidth}{\raggedright\small\strut (c) Open the top right drawer of the dressing table\strut}}\\[1pt]
\includegraphics[width=\AblationPanelWidth]{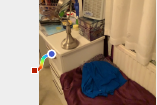} &
\includegraphics[width=\AblationPanelWidth]{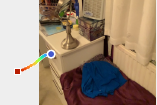} &
\includegraphics[width=\AblationPanelWidth]{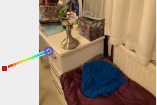} \\
\noalign{\vskip2pt}
\multicolumn{3}{@{}l@{}}{\parbox[t]{\linewidth}{\raggedright\small\strut (d) Move the marker from the cup to the counter\strut}}\\[1pt]
\includegraphics[width=\AblationPanelWidth]{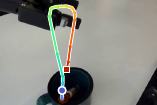} &
\includegraphics[width=\AblationPanelWidth]{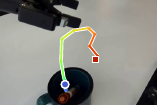} &
\includegraphics[width=\AblationPanelWidth]{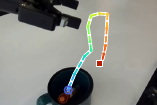} \\
\end{tabular}
\par\vspace{4pt}
\makebox[\linewidth][c]{\input{fig/trajectory_legend.tex}}\par
\endgroup

%% file: tables/ablation.tex
\begin{table}[t]
  \centering
  \caption{\textbf{Ablations and a same-data comparison with AFUN.}
 (a) Architecture, evaluated on LIBERO. (b) Training objective, trained and evaluated on DROID, MolmoSpaces and InternData-M1. (c) \method and AFUN, both trained on AFUN's training split and evaluated on AFUN-eval. Errors are in cm; best in \textbf{bold}.
}
  \label{tab:ablation}
  \small
  \setlength{\tabcolsep}{3.5pt}
  \begin{tabular*}{\linewidth}{@{\extracolsep{\fill}}lcccc@{}}
    \toprule
    Method & ADE\textsubscript{a} & FDE\textsubscript{a} & ADE\textsubscript{r} & FDE\textsubscript{r} \\
    \midrule
    \multicolumn{5}{@{}l}{\textit{(a) Architecture }} \\
    Direct 3D regression & 22.6 & 22.8 & 16.7 & 28.9 \\
    w/o future tokens & 19.3 & 18.5 & 15.7 & 26.9 \\
    \method & \textbf{16.3} & \textbf{13.1} & \textbf{13.4} & \textbf{22.4} \\
    \midrule
    \multicolumn{5}{@{}l}{\textit{(b) Training objective }} \\
    FastWAM-style & 13.3 & 13.6 & 8.3 & 11.4 \\
    \method & \textbf{10.8} & \textbf{11.2} & \textbf{7.1} & \textbf{9.3} \\
    \midrule
    \multicolumn{5}{@{}l}{\textit{(c) Same training data }} \\
    AFUN~\cite{wang2026afun} & 22.5 & 28.1 & 12.0 & 20.4 \\
    \method & \textbf{18.6} & \textbf{21.5} & \textbf{10.4} & \textbf{18.4} \\
    \bottomrule
  \end{tabular*}
\end{table}

%% file: figures/ambiguity.tex
\begin{figure}[t]
  \centering
  \input{fig/ambiguity_real.tex}
  \caption{\textbf{Motion predictions under explicit and ambiguous instructions.}
  (a,c,d,f) When the instruction names the destination, \method predicts nearly identical trajectories.
  (b,e) When the instruction is ambiguous, different initial noise samples lead to different trajectories.
    Trajectories of different colours correspond to different initial noise samples.
}
  \label{fig:ambiguity}
\end{figure}
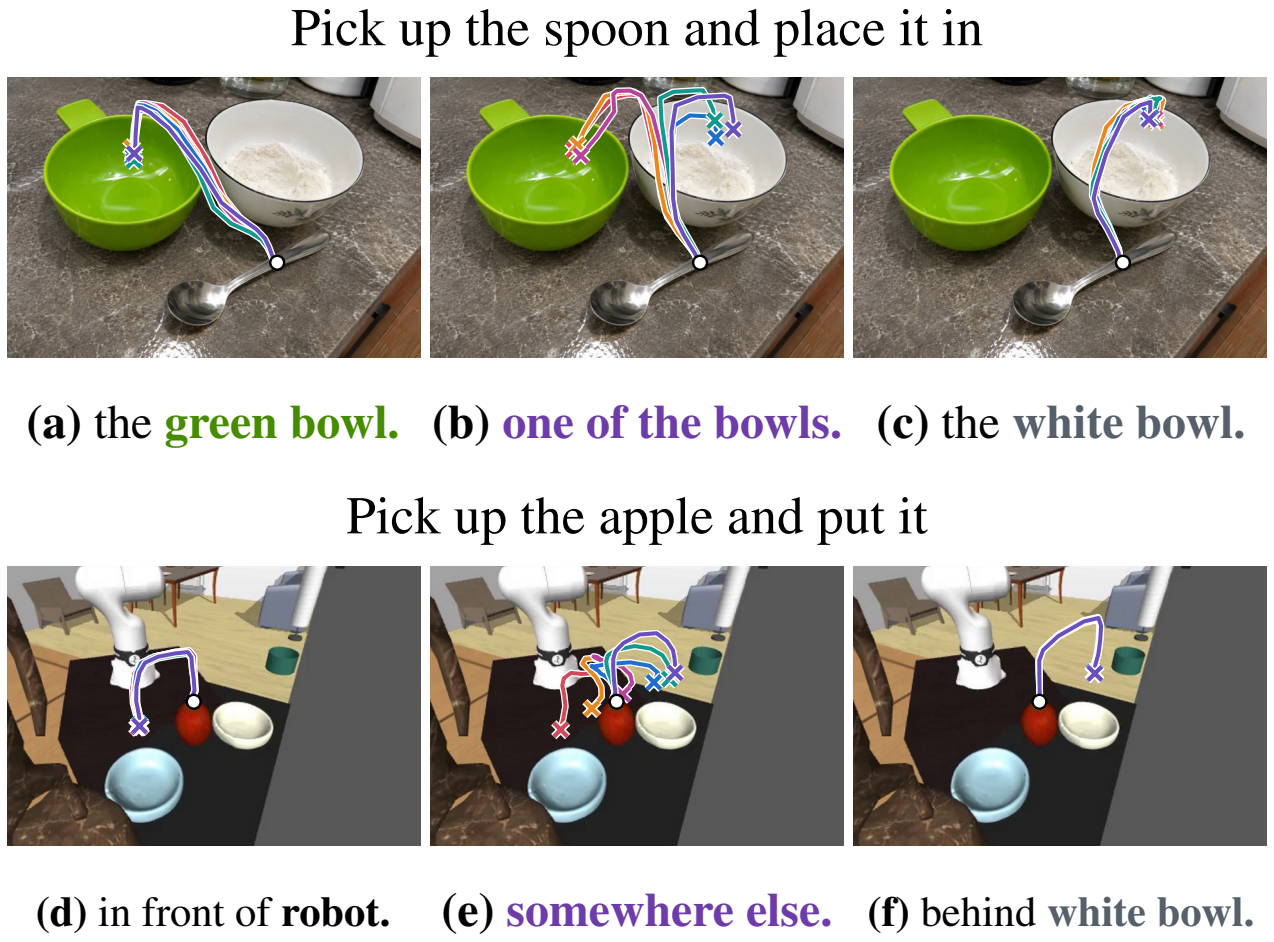

%% file: fig/ambiguity_real.tex
\begingroup
\normalfont\normalsize
\centering
Pick up the spoon and place it in\par\vspace{3pt}
\includegraphics[width=\linewidth]{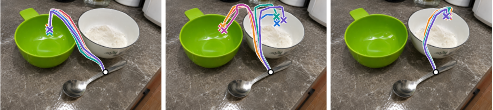}\par\vspace{3pt}
\begin{minipage}[t]{0.327\linewidth}
  \centering\small\textbf{(a)} the \textcolor[RGB]{70,140,0}{\textbf{green bowl.}}
\end{minipage}\hfill
\begin{minipage}[t]{0.327\linewidth}
  \centering\small\textbf{(b)} \textcolor[RGB]{110,60,170}{\textbf{one of the bowls.}}
\end{minipage}\hfill
\begin{minipage}[t]{0.327\linewidth}
  \centering\small\textbf{(c)} the \textcolor[RGB]{86,96,107}{\textbf{white bowl.}}
\end{minipage}\par\vspace{6pt}
Pick up the apple and put it\par\vspace{3pt}
\includegraphics[width=\linewidth]{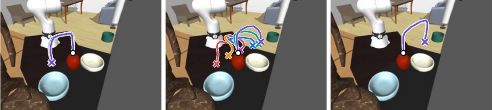}\par\vspace{3pt}
\begin{minipage}[t]{0.327\linewidth}
  \centering\footnotesize\textbf{(d)} in front of \textbf{robot.}
\end{minipage}\hfill
\begin{minipage}[t]{0.327\linewidth}
  \centering\small\textbf{(e)} \textcolor[RGB]{110,60,170}{\textbf{somewhere else.}}
\end{minipage}\hfill
\begin{minipage}[t]{0.327\linewidth}
  \centering\footnotesize\textbf{(f)} behind \textcolor[RGB]{86,96,107}{\textbf{white bowl.}}
\end{minipage}\par
\endgroup

%% file: sec/5_conclusion.tex
\section{Conclusion}
\label{sec:discussion}

\input{figures/contact_input}

We have presented \method, which predicts where an interaction begins and how the contacted part then moves in metric 3D from an RGB image and an instruction.
Using \emph{the future as a query}, it runs a pretrained video DiT once with noise-initialized future tokens, reads their attention to the observed frame together with the observed-frame features, and decodes a heatmap and a depth map for each waypoint.
Trained with trajectory supervision alone, it reduces the average absolute error by more than 40\% relative to AFUN and 3D-HAMSTER across seven test sets.
It is also more accurate and faster than Dream2Flow, which renders and tracks a future video.

\paragraph{Limitations.}
\method requires metric depth; with a monocular estimate, depth errors such as a wrong scale shift the whole predicted trajectory.
Without contact input, accurate contact localization remains difficult for parts that occupy only a small image region (\cref{fig:contact-input}).
It also predicts a single contact and the motion that follows, so tasks that need several contacts or objects remain future work.

%% file: figures/contact_input.tex
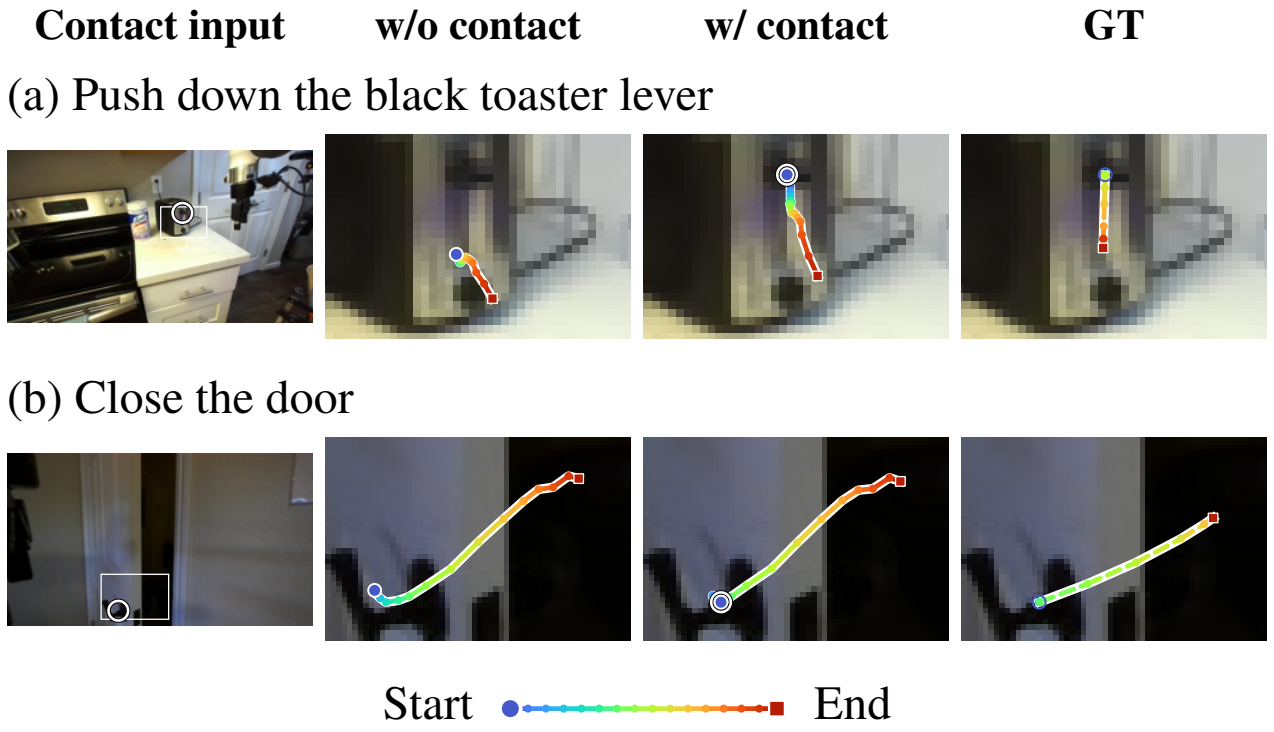
\begin{figure}[t]
  \centering
  \input{fig/contact_input.tex}
  \caption{\textbf{Limitations in fine-grained contact localization.}
  Without contact input, \method may mislocalize the contact point when the target part occupies only a small image region.
The first column shows the full observation with the input contact point (white ring); the other columns enlarge its boxed region.
}
\vspace{-10pt}

  \label{fig:contact-input}
\end{figure}

%% file: fig/contact_input.tex
\begingroup
\normalfont\normalsize\color{black}
\setlength{\tabcolsep}{0pt}
\renewcommand{\arraystretch}{1}
\newcommand{\ContactPanelWidth}{0.2425\linewidth}
\begin{tabular}{@{}c@{\hspace{0.01\linewidth}}c@{\hspace{0.01\linewidth}}c@{\hspace{0.01\linewidth}}c@{}}
\parbox[b]{\ContactPanelWidth}{\centering\footnotesize\textbf{Contact input}} &
\parbox[b]{\ContactPanelWidth}{\centering\footnotesize\textbf{w/o contact}} &
\parbox[b]{\ContactPanelWidth}{\centering\footnotesize\textbf{w/ contact}} &
\parbox[b]{\ContactPanelWidth}{\centering\footnotesize\textbf{GT}} \\[1.5pt]
\multicolumn{4}{@{}l@{}}{\parbox[t]{\linewidth}{\raggedright\small\strut (a) Push down the black toaster lever\strut}}\\[1pt]
\includegraphics[width=\ContactPanelWidth]{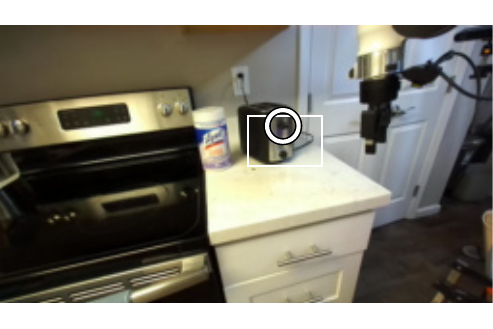} &
\includegraphics[width=\ContactPanelWidth]{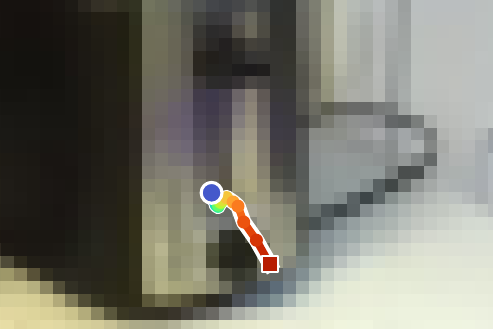} &
\includegraphics[width=\ContactPanelWidth]{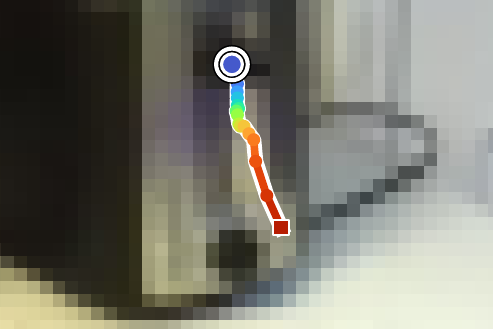} &
\includegraphics[width=\ContactPanelWidth]{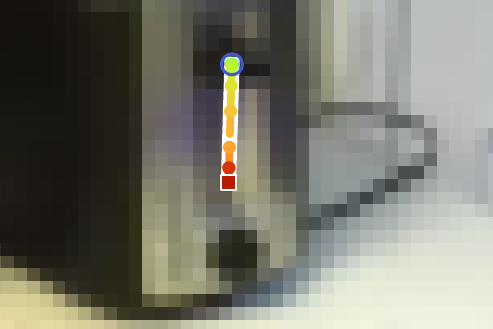} \\
\noalign{\vskip2pt}
\multicolumn{4}{@{}l@{}}{\parbox[t]{\linewidth}{\raggedright\small\strut (b) Close the door\strut}}\\[1pt]
\includegraphics[width=\ContactPanelWidth]{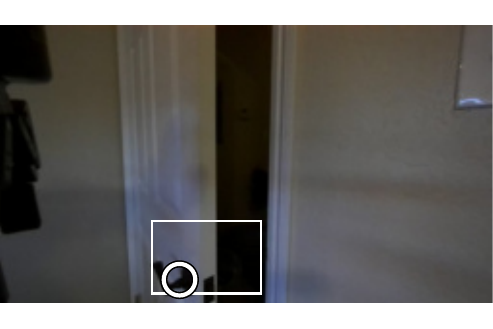} &
\includegraphics[width=\ContactPanelWidth]{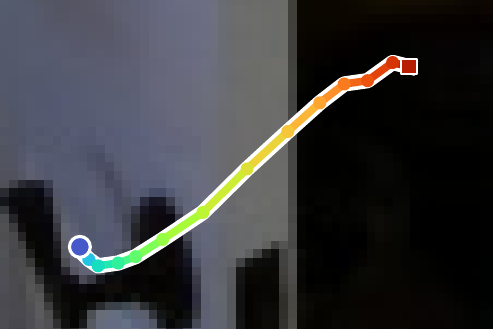} &
\includegraphics[width=\ContactPanelWidth]{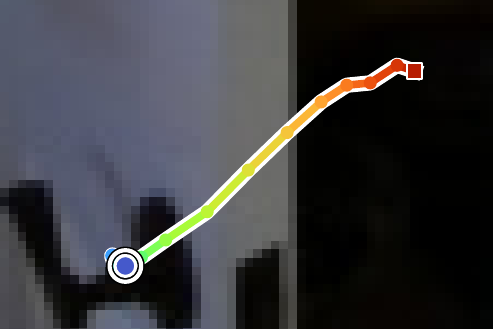} &
\includegraphics[width=\ContactPanelWidth]{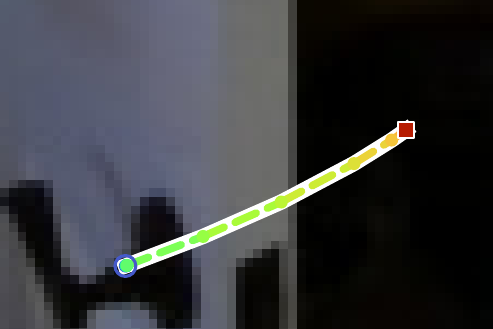} \\
\end{tabular}
\par\vspace{4pt}
\makebox[\linewidth][c]{\input{fig/trajectory_legend.tex}}\par
\endgroup

%% file: sec/X_suppl.tex
\clearpage
\setcounter{page}{1}
\renewcommand{\thepage}{S\arabic{page}}
\maketitlesupplementary
\appendix
\setcounter{figure}{0}\setcounter{table}{0}
\renewcommand{\thefigure}{S\arabic{figure}}\renewcommand{\thetable}{S\arabic{table}}
\crefname{appendix}{Sec.}{Secs.}\Crefname{appendix}{Section}{Sections}
\crefname{subappendix}{Sec.}{Secs.}\Crefname{subappendix}{Section}{Sections}
\crefname{section}{Sec.}{Secs.}\Crefname{section}{Section}{Sections}
\crefname{subsection}{Sec.}{Secs.}\Crefname{subsection}{Section}{Sections}

This supplement provides additional details and results for \method.
\cref{sec:supp:datasets} lists the training and test samples of every source (\cref{sec:supp:data}) and describes how the three robot datasets and LIBERO are converted into trajectories (\cref{sec:supp:construction}).
\cref{sec:supp:implementation} gives the decoder in full (\cref{sec:supp:decoder}) and describes how \method places waypoints beyond the border of the observed image (\cref{sec:supp:offframe}).
\cref{sec:supp:eval} describes how each baseline is run (\cref{sec:supp:eval-baselines}), how the outputs of the methods, which differ in length and representation, are brought to a common format (\cref{sec:supp:eval-resample}), and the FastWAM-style variant of Tab.~2(b) of the main paper (\cref{sec:supp:fastwam}).
\cref{sec:supp:additional} lists the detailed results on every test set (\cref{sec:supp:sota-full}), shows further qualitative comparisons (\cref{sec:supp:more-qualitative}), lists the instructions of Fig.~1 of the main paper (\cref{sec:supp:teaser}), reports how often each baseline returns a valid trajectory (\cref{sec:supp:baseline-availability}), and reports the errors with depth estimated from the RGB image (\cref{sec:supp:depth}).

\section{Data Construction}
\label{sec:supp:datasets}

\subsection{Dataset Statistics}
\label{sec:supp:data}

\cref{tab:supp:data} lists the number of training and test samples of every source. The AFUN annotations are the released rows with a 3D trajectory; we keep AFUN's split, so AFUN-eval is AFUN's test set. DROID is repeated four times per epoch.

\input{tables/supp_data}

\subsection{Dataset Construction}
\label{sec:supp:construction}

We convert the three robot datasets into samples of the AFUN task: an observed RGB image with metric depth and camera intrinsics, an instruction, and the 3D trajectory of the manipulated point. The three conversions share one convention. The manipulated point is the grasp point, the tool centre point (TCP) between the fingertips when the gripper closes on the object. Its trajectory runs from that moment to the release, in the observed camera's frame and in metres, and is resampled linearly to 16 points evenly spaced in time. The observed image is a frame of the same static camera before the contact, in which the object has not yet moved. 

\paragraph{DROID.}
DROID~\cite{khazatsky2024droid} contains real teleoperated episodes recorded by static stereo cameras together with the robot's proprioception. We read the trajectory from the proprioception and use 3D object point tracks~\cite{zhang2026molmomotion} only to check it. An episode rarely contains a single carry: the gripper may close several times, regrasp, or move more than one object, while the crowdsourced instruction describes the whole episode. We therefore select one trajectory per episode in four steps.
\begin{enumerate}
  \item \emph{Holds.} We segment the gripper signal into holds. A hold starts at the step where the fingers stop closing and ends when the gripper opens again. Its trajectory is the path of the TCP, 0.17\,m along the flange axis, mapped into the camera frame with the calibrated extrinsics.
  \item \emph{Object.} The hold must carry the task object. At its start, object tracks must lie within 8\,cm of the TCP in 3D, or, failing that, within 25 pixels of its projection and 15\,cm in 3D. While the hold lasts, these tracks must follow the TCP, with a median deviation of at most 5\,cm, and the object must be moving.
  \item \emph{Extent.} The path must reach 5--80\,cm from its start, be at most 1.5\,m long, last 1--10\,s, and stay at least 24 pixels inside the image.
  \item \emph{Uniqueness.} Because the instruction names the whole episode, episodes with more than one carry of at least 8\,cm and 1\,s are dropped, and shorter holds beside such a carry are dropped as regrasps.
\end{enumerate}
The observed image is the latest frame before the gripper starts to close in which the gripper is clear of the grasp point, at least 10\,cm away in 3D and, in the image, at least 100 pixels or the projection of 10\,cm at the gripper's depth, whichever is larger, at least half of the object tracks are visible, and the object lies within 5\,cm of where it will be grasped. The instruction is the episode's first crowdsourced instruction of at least three words, excluding placeholders, step sequences and multi-task episodes. Depth is estimated from the stereo pair with Fast-FoundationStereo~\cite{wen2026fastfoundationstereo}. Test samples come from held-out episodes, and the DROID episodes of AFUN-eval are kept out of training. This yields 2,510 training samples from 2,166 episodes and 206 test samples from 170 episodes.

\paragraph{MolmoSpaces.}
MolmoSpaces~\cite{kim2026molmospaces} provides simulated pick-and-place episodes with a static exocentric camera, the robot state, the simulator's grasp state and ground-truth 3D tracks of the grasped object. Each episode contains a single pick, so no selection is needed. The grasp point is the TCP at the first step the simulator marks the object as held. We fix it in the object's frame and carry it with the object's rigid motion, fitted to the object's tracks in every frame, from the first contact to the release. The observed image is the earliest frame before the contact in which the object is visible, with at least 90\% of its best pre-contact track visibility; its depth is rendered in the simulator, and the instruction is the task description. Samples whose grasp point lies more than 2\,cm outside the object's tracks, or whose path comes within 5\,cm of the camera, are dropped. The 504 test samples come from 80 held-out houses, and the 23,863 training samples from 3,700 other houses.

\paragraph{InternData-M1.}
InternData-M1~\cite{internmanip2025} provides simulated pick-and-place episodes, each with an instruction of the form ``Move the X to the top of the Y'', seen by two fixed cameras. We use the episodes rendered with depth and camera parameters, keep at most 15 episodes per pick object, and use both views of each episode as separate samples. The grasp point is the TCP, 0.16\,m along the flange axis, at the first frame after the gripper closes in which its width stops changing. We fix it in the frame of the pick object's oriented bounding box and carry it with the box pose until the gripper opens. The observed image is the first frame of the episode, and episodes in which the object moves before the grasp are dropped. Samples whose grasp point lies more than 2\,cm outside the pick box or whose path comes within 10\,cm of a camera plane are dropped. The 468 test samples cover 38 held-out pick objects, and the 23,441 training samples 2,008 other objects.

\paragraph{LIBERO.}
LIBERO~\cite{liu2023libero} is used only for testing. From each of the 40 tasks of its four suites, LIBERO-10, LIBERO-Goal, LIBERO-Object and LIBERO-Spatial, we take 20 of the 50 demonstrations in a fixed random order, which gives 800 test samples. The observed image and its depth are rendered from the saved initial simulator state, before the first action, with the camera intrinsics of the agent-view camera. The trajectory is the path of the end-effector from the first time the gripper closes to the next time it opens, in the observed camera's frame, and the instruction is the task description. 

\section{Implementation Details}
\label{sec:supp:implementation}

\subsection{Decoder}
\label{sec:supp:decoder}

\input{figures/supp_decoder}

\paragraph{Architecture.}
The heatmap and depth branches share one architecture, with separate weights and different output layers (\cref{fig:supp:decoder}). A $1\times1$ convolution first maps the 9,219 channels of the readout grid $\mathbf F$, three blocks of 3,072 feature channels and one future-attention channel each, to 256. Starting from $\mathbf F$ at stride 32, four upsampling stages double the resolution to strides 16, 8, 4 and 2, with 192, 128, 64 and 32 channels, and add skip features: $\mathbf{x}$ and $\mathbf F$ at stride 16, the RGB features and $\mathbf F$ at stride 8, and the RGB features and $\mathbf{x}$ at stride 4. A convolutional stem computes the RGB features of $I$ at strides 2, 4 and 8. The skips of $\mathbf F$ and $\mathbf{x}$ enter through $1\times1$ convolutions, initialized to zero except the stride-16 one of $\mathbf{x}$. A final $1\times1$ convolution maps the stride-2 features to the output maps, which are bilinearly upsampled to the input resolution, and each heatmap $H_n$ is normalized by a softmax over all pixels.

\paragraph{Depth input.}
The depth $Z$ enters the decoder as four channels: the depth in log metres, its validity mask, and the ray direction $\big((u_x-c_x)/f_x,(u_y-c_y)/f_y\big)$ of every pixel centre $\mathbf{u}=(u_x,u_y)$, with $f_x,f_y,c_x,c_y$ the entries of $K$. A $3\times3$ convolution with stride 2, a GELU and a zero-initialized $1\times1$ convolution map them to 32 channels, which are added to the RGB stem's stride-2 features, so the depth reaches all RGB features. Because of the zero initialization, each decoder starts from its RGB-only version.

\paragraph{Contact input.}
The optional contact pixel $\mathbf u_{\mathrm c}$ is rasterized as a Gaussian with a standard deviation of 4 RGB pixels, or one feature cell at the coarse scale, together with a binary presence map; both are zero outside the observed frame. Each decoder network adds the two maps at its stride-32 input and to the stride-2 features of its RGB stem, each scale through its own projection: a $3\times3$ convolution to 32 channels, a GELU and a zero-initialized $1\times1$ convolution, whose output is multiplied by the presence flag. When a contact pixel is given, the start depth $z_1=\exp D_1(\mathbf{u}_{\mathrm{c}})$ is read from the start log-depth map by bilinear interpolation. During training, whether a sample receives its contact pixel is drawn anew at every step, and starts outside the image are never given.

\paragraph{Start-relative depth.}
Only the start depth is predicted in metres: the depth network outputs the log-depth map $D_1$ and, for every later waypoint, a map $R_n$ of log ratios to the start depth. The log-depth map of Eq.~(3) of the main paper is $D_n=R_n+\log z_1$ for $n\geq2$, so that $z_n=z_1\exp\sum_{\mathbf{u}}H_n(\mathbf{u})\,R_n(\mathbf{u})$. This separates the absolute scale of the scene from the depth change along the motion.

\subsection{Off-Frame Waypoints}
\label{sec:supp:offframe}

An interaction often carries the object out of the camera's view: a door swings past the image border, or an object is carried to a destination outside the frame. Waypoints of such trajectories have no pixel in the observed image, so a decoder that reads every waypoint from an image-aligned heatmap cannot place them by the heatmap alone.
The heatmap targets are clamped to the image, so a waypoint that leaves the frame would otherwise be lifted from the image border. The depth network therefore also outputs a two-channel offset map $O_n$ per waypoint. Averaging it under the predicted heatmap gives a correction $\mathbf{o}_n$, which is added to the image position $\mathbf{u}_n$ of Eq.~(3) of the main paper before back-projection. The output layer of the offset maps is initialized to zero, so that training starts from in-frame points. The heatmap thus marks the image location from which the waypoint is read, typically near the border it crosses, while the offset and the depth place it beyond that border. 

\input{tables/supp_sota_full}

\input{tables/supp_teaser}

\input{tables/supp_baseline_coverage}

\input{tables/supp_depth_source}

\input{figures/supp_qualitative}

\section{Evaluation Protocol}
\label{sec:supp:eval}

\subsection{Baseline Inference}
\label{sec:supp:eval-baselines}

Every baseline runs with its released weights and inference code on the observed RGB image at its native resolution, the instruction as written and the camera intrinsics. Baselines that take depth receive the same metric depth map as \method.

\paragraph{Without contact input.}
\begin{itemize}
  \item AFUN~\cite{wang2026afun} uses its released checkpoint and its own segmentation and motion pipeline.
  \item RoboTracer~\cite{zhou2025robotracer} uses the released RoboBrain~2.5 8B checkpoint (RoboBrain2.5-8B-NV)~\cite{tan2026robobrain25} with the prompt for 3D end-effector-centric waypoints of its released inference code.
  \item 3D-HAMSTER~\cite{hwang2026hamster3d} uses the prompt of its released code and greedy decoding with a budget of 1,024 tokens.
  \item Dream2Flow~\cite{dharmarajan2025dream2flow} generates the video with Wan2.2-TI2V-5B~\cite{wan2025} instead of the video model of the release: 121 frames at 24\,fps, 50 denoising steps and a guidance scale of 5, from a prompt that restates the instruction as a hand performing it in front of a static camera. As in the release, the object named in the instruction is detected by Grounding DINO~\cite{liu2024groundingdino} and segmented by SAM~2~\cite{ravi2025sam2}; when no box passes the detection thresholds of the release, the highest-scoring box is used. The query is the centroid of the mask, moved to the nearest mask pixel with valid depth and back-projected with the observed depth. CoTracker3~\cite{karaev2024cotracker3} tracks it through the video, and the depth that SpatialTrackerV2~\cite{xiao2025spatialtrackerv2} estimates for the video, scaled to the observed depth on the object mask, lifts the track to 3D.
\end{itemize}

\paragraph{With contact input.}
\begin{itemize}
  \item General Flow~\cite{yuan2024generalflow} uses its released ScaleGFlow-B checkpoint. Its input point cloud is back-projected from all valid depth pixels, downsampled on a 2\,cm voxel grid, cropped to the points within 0.4\,m of the query along each axis and reduced to 2,048 points by farthest-point sampling. The instruction is embedded by CLIP ViT-B/32~\cite{radford2021clip}, and a single sample is drawn.
  \item MolmoMotion~\cite{zhang2026molmomotion} uses its released 4B checkpoint, which takes eight query points, so the contact is repeated eight times and the first track is kept. Decoding is greedy, with a budget of 5,120 tokens.
  \item Dream2Flow tracks the projected contact instead of the mask centroid, in the same video.
\end{itemize}

\paragraph{LIBERO.}
On LIBERO, every method receives the rendered initial image and depth of \cref{sec:supp:construction}, with the task description as the instruction. With contact input, the contact is the end-effector position when the gripper first closes, which is the start of the ground-truth trajectory; \method receives its projection into the image.

\subsection{Common Trajectory Format}
\label{sec:supp:eval-resample}

All errors are computed on 16 waypoints in the observed camera frame. The methods return paths of different lengths, so every path, ground truth and prediction alike, is brought to 16 points in the same way: a path $\mathbf q_1,\ldots,\mathbf q_M$ is linearly interpolated over its normalized point index, at the 16 evenly spaced positions $(k-1)/15$, $k=1,\ldots,16$, of the grid $(m-1)/(M-1)$, $m=1,\ldots,M$. The first and last points are kept exactly.

\paragraph{Ground truth.}
For DROID, MolmoSpaces and InternData-M1, the grasp-point path from contact to release is sampled at the recording rate (\cref{sec:supp:construction}); because the recorded steps are evenly spaced in time, so are its 16 waypoints. For AFUN-eval, the 3D points of the released annotation are resampled. For LIBERO, the end-effector positions at every control step from the first gripper closing to the next opening are resampled.

\paragraph{Predictions.}
\begin{itemize}
  \item \method outputs 16 waypoints directly, and no resampling is applied.
  \item AFUN predicts B\'ezier control points relative to its start point, and its released inference code samples the curve at 31 evenly spaced parameter values, including the start.
  \item 3D-HAMSTER outputs a list of waypoints, each with image coordinates on a $0$--$1000$ grid, a metric depth and a gripper action. We back-project them with the camera intrinsics and keep the segment from the first gripper-close action to the next gripper-open action. If the gripper never closes, the whole list is kept; if it does not open again, the segment runs to the last waypoint.
  \item RoboTracer outputs a list of $(x,y,d)$ tuples of variable length, with image coordinates on a $0$--$1000$ grid and a depth per point, which we read in metres and back-project with the camera intrinsics.
  \item Dream2Flow tracks its query through the 121 frames of the generated video, 5\,s at 24\,fps. The path starts at the 3D query and adds the 3D displacement of the tracked point in every frame; a frame in which the track is invalid repeats the last valid position. Its 121 points are resampled.
  \item General Flow predicts three future positions of its query; with the query prepended, its path has 4 points.
  \item MolmoMotion predicts 32 future steps of its query, and a step it does not emit keeps zero displacement; with the query prepended, its path has 33 points.
\end{itemize}

\subsection{FastWAM-Style Joint Video and Trajectory Training}
\label{sec:supp:fastwam}

We describe the FastWAM-style variant of Tab.~2(b) of the main paper, modelled on Fast-WAM~\cite{yuan2026fastwam}, and the \method reference it is compared with.

\paragraph{Architecture.}
The variant pairs the video model with a separate trajectory expert, in place of our readout and decoder. The video expert is Wan2.2-TI2V-5B with rank-32 LoRA~\cite{hu2022lora} adapters on the self- and cross-attention projections of all 30 blocks, as in \method. The trajectory expert has 30 transformer blocks of width 96 with feed-forward width 384, one per video block. In each block, its tokens are projected into the attention space of the corresponding video block, 24 heads of 128 channels, through rank-4 factorized projections, and attend jointly with the video tokens. It has 6.7M trainable weights, 53.9M in total with the adapters. The attention mask follows Fast-WAM: the observed-frame tokens attend only to themselves, the future-video tokens attend to all video tokens, video tokens never attend to trajectory tokens, and trajectory tokens attend to the observed-frame tokens and to all trajectory tokens. The future video therefore never influences the trajectory at inference.

\paragraph{Trajectory and objective.}
Each of the 16 waypoints is one trajectory token with state $(2u-1,\,2v-1,\,\log z_n/z_1)$, its frame-normalized image coordinates and its log depth relative to the start. Both experts are trained with flow matching~\cite{lipman2023flow}, by the mean squared error of the predicted velocity on the future-video latents and on the trajectory states. The future video consists of the observed frame and 8 frames sampled uniformly from the contact to the release, which the video VAE encodes into three latent frames.

\paragraph{Inference.}
At inference, the observed frame is encoded once and its keys and values are cached; no future video is generated. The trajectory is integrated from noise in 20 Euler steps. The start depth $z_1$ is the median of the observed depth around the predicted start pixel, which converts the predicted ratios to metres.

\paragraph{Training.}
The variant trains on the 49,814 trajectories of DROID, MolmoSpaces and InternData-M1, with DROID repeated four times per epoch. It uses the optimizer and schedule of \method, with the decoder learning rate applied to the trajectory expert; AdamW~\cite{loshchilov2019adamw} uses $\beta=(0.9,0.95)$ and weight decay 0.01, with 300 warm-up steps and gradient clipping at 1.

\paragraph{\method reference.}
The \method row of Tab.~2(b) of the main paper trains on the same 49,814 trajectories, with the same repetition of DROID, adapters, batch size and number of updates. Unlike the model of Tab.~1, it is not trained on AFUN, because the AFUN annotations do not include the future frames that the video objective of the variant needs. Its decoder receives camera rays but no sensor-depth or depth-validity channels and predicts only the log ratios to the start depth, with its metric losses normalized by the annotated start depth during training. At evaluation, the start depth is recovered in the same way as for the variant. It has 56.9M trainable weights, 47.2M in the adapters and 9.7M in the decoder.

\section{Additional Results}
\label{sec:supp:additional}

\subsection{Comparison on Every Test Set}
\label{sec:supp:sota-full}

\cref{tab:supp:sota-full} lists all four errors on each of the seven test sets for the comparison in Tab.~1 of the main paper, with the same input settings.

\subsection{Additional Qualitative Results}
\label{sec:supp:more-qualitative}

\cref{fig:supp:qualitative} compares \method with AFUN and 3D-HAMSTER on two further examples from each of the seven test sets, without a contact-point input. The web page included in the supplementary material (\texttt{index.html}) shows further comparisons with the same baselines, both on the image and in 3D, as well as forecasts of \method on rendered frames in which the camera, the object or its goal moves.

\subsection{Examples of Figure 1}
\label{sec:supp:teaser}

Fig.~1 of the main paper shows predictions of \method for 13 instructions in a living room with an open kitchen. \cref{tab:supp:teaser} lists the instructions in full.

\subsection{Baseline Success Rates}
\label{sec:supp:baseline-availability}

\cref{tab:supp:baseline-coverage} lists the percentage of test samples for which each baseline returns a valid trajectory. The baselines built on vision-language models, 3D-HAMSTER, RoboTracer and MolmoMotion, occasionally return an output that does not form a valid trajectory. Samples without a valid trajectory are filtered out rather than scored as errors: the averages of each baseline in Tab.~1 of the main paper and in \cref{tab:supp:sota-full} cover only the samples for which it returns a valid trajectory, as counted in \cref{tab:supp:baseline-coverage}.

\subsection{Metric Depth Input and Prediction from RGB}
\label{sec:supp:depth}

A deployed system may have only an RGB image and an instruction. We therefore evaluate the end-to-end setting in which the depth input is replaced by the metric depth that MoGe-2~\cite{wang2025moge2} estimates from the observed RGB image, so that the metric trajectory is predicted from the image, the instruction and the camera intrinsics alone. MoGe-2 receives the known horizontal field of view, and the camera intrinsics are unchanged. Its predicted validity mask replaces the sensor validity mask. We rerun AFUN and 3D-HAMSTER, which also take metric depth as input, in the same way, all without a contact-point input.

\paragraph{End-to-end accuracy.}
\cref{tab:supp:depth-source} compares the two settings. With depth from RGB alone, \method keeps the lowest errors in every domain group and in all four metrics, with an overall ADE\textsubscript{a} of 19.8\,cm against 31.5\,cm for AFUN and 31.8\,cm for 3D-HAMSTER. Its relative errors change by at most 1.6\,cm in every group, whereas its absolute errors increase by 3.3 to 11.2\,cm.

%% file: tables/supp_data.tex
\begin{table}[h]
  \centering
  \caption{\textbf{Samples per source.}}
  \label{tab:supp:data}
  \small
  \setlength{\tabcolsep}{4pt}
  \begin{tabular}{@{}llrr@{}}
    \toprule
    Source & Domain & Train & Test \\
    \midrule
    \multicolumn{4}{@{}l}{\emph{AFUN}~\cite{wang2026afun}} \\
    \quad SceneFun3D~\cite{delitzas2024scenefun3d} & scanned scenes & 39,772 & 721 \\
    \quad RoboMIND~\cite{wu2024robomind} & real robot & 2,197 & 52 \\
    \quad RoboMIND2~\cite{hou2025robomind2} & real robot & -- & 156 \\
    \quad ViTra~\cite{vitra2025} & human video & 1,205 & 11 \\
    \quad DROID~\cite{khazatsky2024droid} & real robot & 816 & 25 \\
    \quad RH20T (human)~\cite{fang2023rh20t} & human video & 315 & 12 \\
    \quad AgiBot~\cite{bu2025agibot} & real robot & 299 & 8 \\
    \quad RH20T~\cite{fang2023rh20t} & real robot & 93 & -- \\
    \quad CALVIN~\cite{mees2022calvin} & simulated robot & 46 & 13 \\
    \quad RLBench~\cite{james2020rlbench} & simulated robot & 6 & -- \\
    \quad Total & & 44,749 & 998 \\
    \midrule
    MolmoSpaces~\cite{kim2026molmospaces} & simulated robot & 23,863 & 504 \\
    DROID~\cite{khazatsky2024droid} & real robot & 2,510 & 206 \\
    InternData-M1~\cite{internmanip2025} & simulated robot & 23,441 & 468 \\
    LIBERO~\cite{liu2023libero} & simulated robot & -- & 800 \\
    \midrule
    Total & & 94,563 & 2,976 \\
    \bottomrule
  \end{tabular}
\end{table}

%% file: figures/supp_decoder.tex
\begin{figure*}[t]
  \centering
  \begin{tikzpicture}[
      font=\footnotesize,
      >={Straight Barb[length=3.2pt,width=5pt]},
      every edge/.style={draw,->,line width=0.6pt},
      flow/.style={->,line width=0.6pt,draw=black!75},
      skip/.style={->,line width=0.6pt,draw=black!55},
      cflow/.style={->,line width=0.6pt,draw=orange!85!black,dashed},
      stage/.style={draw=violet!55,fill=violet!10,rounded corners=2pt,minimum width=1.55cm,minimum height=0.95cm,align=center,line width=0.6pt},
      stem/.style={draw=black!45,fill=black!6,rounded corners=2pt,minimum width=1.55cm,minimum height=0.8cm,align=center,line width=0.6pt},
      input/.style={draw=black!45,fill=white,rounded corners=2pt,minimum height=0.8cm,align=center,line width=0.6pt},
      contact/.style={draw=orange!85!black,fill=orange!8,dashed,rounded corners=2pt,minimum height=0.8cm,align=center,line width=0.6pt},
      op/.style={align=center,font=\scriptsize,text=black!70},
    ]
    \def\cA{2.6}\def\cB{4.8}\def\cC{7.0}\def\cD{9.2}\def\cE{11.4}
    \node[input,minimum width=2.3cm] (F) at (0,3.0) {Readout grid $\mathbf F$\\9,219 ch};
    \node[input,minimum width=2.3cm] (X) at (0,1.75) {VAE latent $\mathbf x$\\48 ch, stride 16};
    \draw[line width=0.6pt,draw=black!75] (F.east) -- node[op,above,pos=0.55] {resample to 1/8, $1{\times}1$ conv to 256} (\cC,3.0);
    \draw[line width=0.6pt,draw=black!75] (X.east) -- node[op,above,pos=0.88] {resample to 1/4} (\cD,1.75);
    \node[stage] (T32) at (\cA,0) {1/32\\256 ch};
    \node[stage] (T16) at (\cB,0) {1/16\\192 ch};
    \node[stage] (T8)  at (\cC,0) {1/8\\128 ch};
    \node[stage] (T4)  at (\cD,0) {1/4\\64 ch};
    \node[stage] (T2)  at (\cE,0) {1/2\\32 ch};
    \foreach \a/\b in {T32/T16,T16/T8,T8/T4,T4/T2}
      \draw[flow] (\a) -- node[op,above] {$\uparrow\!2$} (\b);
    \draw[skip] (\cA,3.0) -- node[op,left,pos=0.3] {area mean} (T32.north);
    \draw[skip] ([xshift=-6pt]\cB,3.0) -- node[op,left,pos=0.12] {area mean, $1{\times}1$} ([xshift=-6pt]T16.north);
    \draw[skip] (\cC,3.0) -- node[op,right,pos=0.12] {$1{\times}1$} (T8.north);
    \draw[skip] ([xshift=6pt]\cB,1.75) -- node[op,right,pos=0.45] {area mean, $1{\times}1$} ([xshift=6pt]T16.north);
    \draw[skip] (\cD,1.75) -- node[op,right,pos=0.45] {$1{\times}1$} (T4.north);
    \node[stem] (S2) at (\cE,-2.0) {RGB stem\\1/2, 32 ch};
    \node[stem] (S4) at (\cD,-2.0) {1/4\\64 ch};
    \node[stem] (S8) at (\cC,-2.0) {1/8\\128 ch};
    \draw[flow] (S2) -- (S4);
    \draw[flow] (S4) -- (S8);
    \draw[skip] (S8) -- (T8);
    \draw[skip] (S4) -- (T4);
    \node[input,minimum width=1.2cm] (I) at (\cE+0.5,-3.6) {Image $I$};
    \node[input,minimum width=2.6cm] (Z) at (\cC+0.6,-3.6) {Depth $Z$: log depth,\\validity, rays from $K$};
    \node[contact,minimum width=2.3cm] (C) at (0.1,-3.6) {Contact $\mathbf u_{\mathrm c}$ (optional):\\Gaussian + presence};
    \draw[flow] (I.north) -- node[op,right] {conv} (I.north |- S2.south);
    \draw[flow] (Z.east) -| node[op,above,pos=0.33] {$3{\times}3$/2,\\GELU, $1{\times}1$} ([xshift=-14pt]S2.south);
    \draw[cflow] (C.north) |- node[op,pos=0.25,right,text=orange!70!black] {$3{\times}3$, GELU, $1{\times}1$} (T32.west);
    \draw[cflow] (C.south) -- ++(0,-0.45) -| ([xshift=0.45cm]S2.east) -- (S2.east);
    \node[stage,minimum width=1.8cm,fill=violet!4] (O) at (\cE+2.3,0) {$1{\times}1$ conv,\\bilinear to $H{\times}W$};
    \draw[flow] (T2) -- (O);
    \node[align=left,anchor=north,font=\footnotesize] at ([yshift=-6pt]O.south) {heatmap branch: $H_n$\\depth branch: $D_1$, $R_n$, $O_n$};
  \end{tikzpicture}
  \caption{\textbf{Decoder architecture.} Each of the two decoder branches upsamples the readout grid $\mathbf F$ from stride 32 to stride 2 (violet) and adds skip features from $\mathbf F$, the VAE latent $\mathbf x$ and an RGB stem (grey). The depth input enters the RGB stem at stride 2; the optional contact (orange, dashed) enters at stride 32 and at the stem's stride 2. Strides are relative to the image. The skip projections of $\mathbf F$ and $\mathbf x$, except the stride-16 one of $\mathbf x$, and the depth and contact projections are initialized to zero.}
  \label{fig:supp:decoder}
\end{figure*}
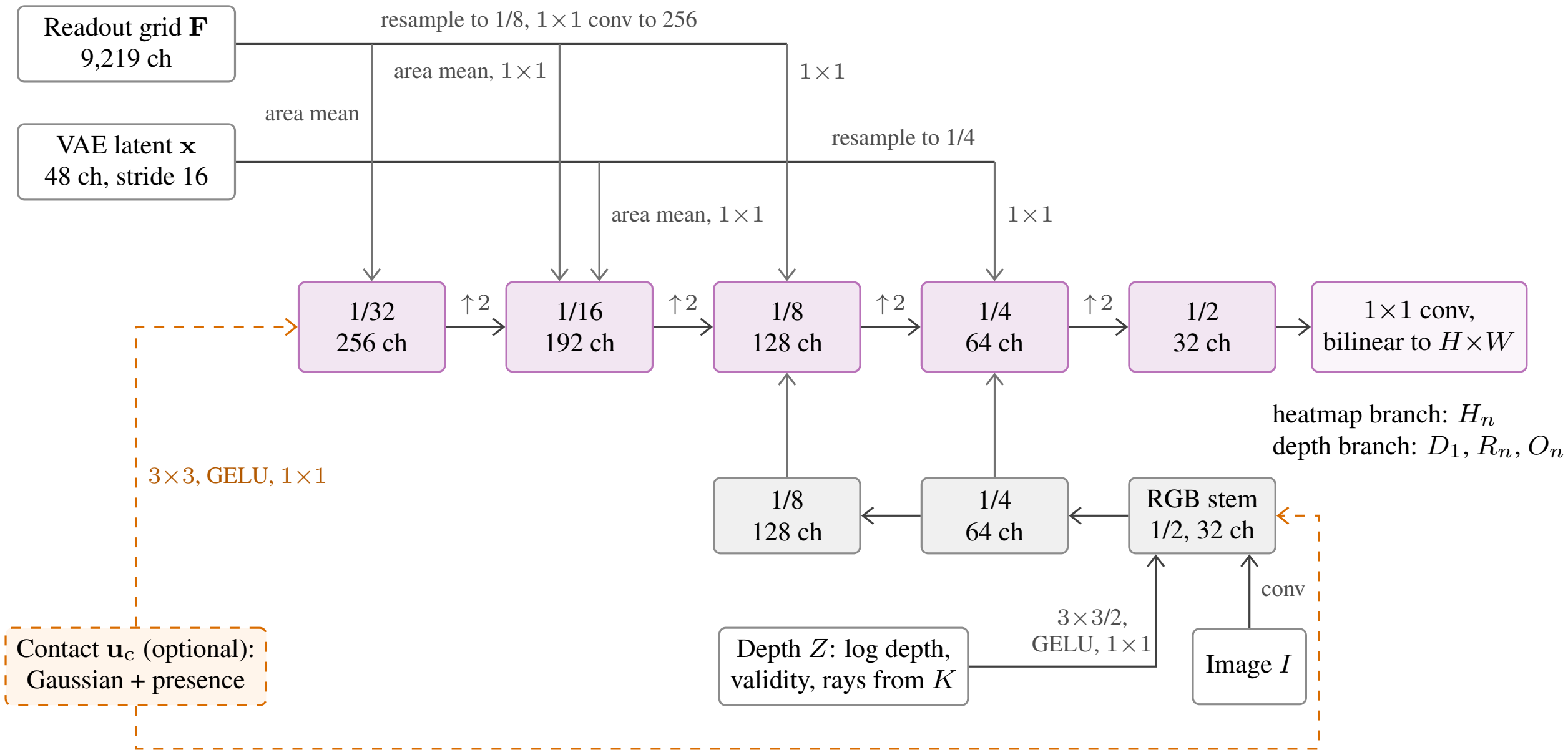

%% file: tables/supp_sota_full.tex
\begin{table*}[t]
  \centering
  \caption{\textbf{Errors on every test set.} Errors in cm, lower is better; a and r mark absolute and start-relative errors. Input settings and coverage follow Tab.~1 of the main paper. All averages the seven test sets with equal weight, as in Tab.~1 of the main paper. Bold marks the best result per row and setting.}
  \label{tab:supp:sota-full}
  \footnotesize
  \setlength{\tabcolsep}{2pt}
  \begin{tabular}{@{}lc@{\hspace{2.5pt}}c@{\hspace{2.5pt}}c@{\hspace{2.5pt}}c@{\hspace{6pt}}c@{\hspace{2.5pt}}c@{\hspace{2.5pt}}c@{\hspace{2.5pt}}c@{\hspace{6pt}}c@{\hspace{2.5pt}}c@{\hspace{2.5pt}}c@{\hspace{2.5pt}}c@{\hspace{6pt}}c@{\hspace{2.5pt}}c@{\hspace{2.5pt}}c@{\hspace{2.5pt}}c@{}}
    \toprule
    \multicolumn{17}{@{}l}{\textit{Without contact-point input}} \\
    & \multicolumn{4}{c}{AFUN} & \multicolumn{4}{c}{3D-HAMSTER} & \multicolumn{4}{c}{RoboTracer} & \multicolumn{4}{c}{\method} \\
    \cmidrule(l{1pt}r{1pt}){2-5}\cmidrule(l{1pt}r{1pt}){6-9}\cmidrule(l{1pt}r{1pt}){10-13}\cmidrule(l{1pt}r{1pt}){14-17}
    Test set & ADE\textsubscript{a} & FDE\textsubscript{a} & ADE\textsubscript{r} & FDE\textsubscript{r} & ADE\textsubscript{a} & FDE\textsubscript{a} & ADE\textsubscript{r} & FDE\textsubscript{r} & ADE\textsubscript{a} & FDE\textsubscript{a} & ADE\textsubscript{r} & FDE\textsubscript{r} & ADE\textsubscript{a} & FDE\textsubscript{a} & ADE\textsubscript{r} & FDE\textsubscript{r} \\
    \midrule
    AFUN-test & 9.8 & 13.2 & 8.1 & 13.1 & 46.4 & 49.4 & 11.1 & 18.9 & 64.2 & 65.4 & 11.0 & 20.3 & \textbf{7.7} & \textbf{10.1} & \textbf{4.6} & \textbf{9.5} \\
    SceneFun3D & 32.5 & 38.7 & 10.0 & 19.8 & 50.1 & 60.5 & 20.1 & 39.0 & 52.1 & 62.5 & 27.1 & 51.3 & \textbf{24.7} & \textbf{29.1} & \textbf{8.9} & \textbf{16.7} \\
    RoboMIND2 & 25.1 & 32.5 & 17.8 & 28.3 & 26.2 & 30.2 & 18.7 & 28.2 & 38.1 & 41.2 & \textbf{16.0} & \textbf{23.3} & \textbf{23.0} & \textbf{25.6} & 16.2 & 24.2 \\
    \midrule
    DROID & 21.1 & 25.9 & 16.0 & 25.8 & 12.3 & 13.6 & 10.6 & 13.4 & 15.7 & 14.7 & 23.6 & 24.9 & \textbf{11.2} & \textbf{13.1} & \textbf{9.8} & \textbf{13.3} \\
    MolmoSpaces & 30.0 & 34.4 & 15.6 & 28.4 & 16.9 & 16.6 & 12.6 & 18.7 & 21.1 & 16.8 & 37.3 & 45.0 & \textbf{6.0} & \textbf{5.5} & \textbf{3.6} & \textbf{4.5} \\
    InternData-M1 & 33.7 & 32.4 & 25.8 & 37.8 & 12.2 & 10.2 & 11.0 & 13.4 & 45.9 & 45.7 & 36.7 & 38.7 & \textbf{7.7} & \textbf{7.4} & \textbf{7.2} & \textbf{9.1} \\
    \midrule
    LIBERO & 21.1 & 26.4 & 18.6 & 32.4 & 27.7 & 30.1 & 16.8 & 27.7 & 33.7 & 31.9 & 23.2 & 30.2 & \textbf{16.3} & \textbf{13.1} & \textbf{13.4} & \textbf{22.4} \\
    \midrule
    All & 24.7 & 29.1 & 16.0 & 26.5 & 27.4 & 30.1 & 14.4 & 22.7 & 38.7 & 39.7 & 25.0 & 33.4 & \textbf{13.8} & \textbf{14.8} & \textbf{9.1} & \textbf{14.3} \\
    \midrule
    \addlinespace[3pt]
    \multicolumn{17}{@{}l}{\textit{With ground-truth contact-point input}} \\
    & \multicolumn{4}{c}{Dream2Flow} & \multicolumn{4}{c}{General Flow} & \multicolumn{4}{c}{MolmoMotion} & \multicolumn{4}{c}{\method} \\
    \cmidrule(l{1pt}r{1pt}){2-5}\cmidrule(l{1pt}r{1pt}){6-9}\cmidrule(l{1pt}r{1pt}){10-13}\cmidrule(l{1pt}r{1pt}){14-17}
    Test set & ADE\textsubscript{a} & FDE\textsubscript{a} & ADE\textsubscript{r} & FDE\textsubscript{r} & ADE\textsubscript{a} & FDE\textsubscript{a} & ADE\textsubscript{r} & FDE\textsubscript{r} & ADE\textsubscript{a} & FDE\textsubscript{a} & ADE\textsubscript{r} & FDE\textsubscript{r} & ADE\textsubscript{a} & FDE\textsubscript{a} & ADE\textsubscript{r} & FDE\textsubscript{r} \\
    \midrule
    AFUN-test & 12.3 & 26.1 & 12.3 & 26.1 & 8.4 & 22.0 & 8.4 & 22.0 & 17.3 & 35.7 & 17.3 & 35.7 & \textbf{6.3} & \textbf{9.3} & \textbf{4.7} & \textbf{9.2} \\
    SceneFun3D & 29.0 & 47.9 & 29.0 & 47.9 & 20.8 & 40.4 & 20.8 & 40.4 & 25.6 & 49.9 & 25.6 & 49.9 & \textbf{11.4} & \textbf{18.5} & \textbf{8.9} & \textbf{16.8} \\
    RoboMIND2 & 20.0 & 33.1 & 20.0 & 33.1 & \textbf{18.4} & 31.7 & 18.4 & 31.7 & 25.0 & 43.8 & 25.0 & 43.8 & 19.3 & \textbf{24.8} & \textbf{16.6} & \textbf{23.2} \\
    \midrule
    DROID & 18.8 & 27.4 & 18.8 & 27.4 & 18.2 & 26.5 & 18.2 & 26.5 & 21.8 & 33.5 & 21.8 & 33.5 & \textbf{10.5} & \textbf{13.1} & \textbf{9.6} & \textbf{12.8} \\
    MolmoSpaces & 18.0 & 29.1 & 18.0 & 29.1 & 18.1 & 30.5 & 18.1 & 30.5 & 14.7 & 30.5 & 14.7 & 30.5 & \textbf{4.6} & \textbf{4.8} & \textbf{3.5} & \textbf{4.3} \\
    InternData-M1 & 28.6 & 38.4 & 28.6 & 38.4 & 26.8 & 36.5 & 26.8 & 36.5 & 28.9 & 41.2 & 28.9 & 41.2 & \textbf{6.5} & \textbf{7.4} & \textbf{6.1} & \textbf{7.4} \\
    \midrule
    LIBERO & 21.3 & 33.0 & 21.3 & 33.0 & 18.6 & 31.0 & 18.6 & 31.0 & 17.9 & 34.3 & 17.9 & 34.3 & \textbf{11.7} & \textbf{16.0} & \textbf{10.2} & \textbf{15.3} \\
    \midrule
    All & 21.1 & 33.6 & 21.1 & 33.6 & 18.5 & 31.2 & 18.5 & 31.2 & 21.6 & 38.4 & 21.6 & 38.4 & \textbf{10.0} & \textbf{13.4} & \textbf{8.5} & \textbf{12.7} \\
    \bottomrule
  \end{tabular}

\end{table*}

%% file: tables/supp_teaser.tex
\begin{table}[!t]
  \centering
  \caption{\textbf{Instructions of Fig.~1 of the main paper.}}
  \label{tab:supp:teaser}
  \footnotesize
  \begin{tabular*}{\linewidth}{@{\extracolsep{\fill}}rl@{}}
    \toprule
    & Instruction \\
    \midrule
    1 & Slide the drawer straight out. \\
    2 & Open the left upper kitchen cabinet door. \\
    3 & Open the fridge. \\
    4 & Pull the microwave door open to the left. \\
    5 & Pull open the oven door. \\
    6 & Tilt the faucet handle upward. \\
    7 & Pick up the spoon and put it in the green bowl. \\
    8 & Move the white cup above the coaster. \\
    9 & Raise the kettle. \\
    10 & Move the blue bottle above the cutting board. \\
    11 & Raise the sponge. \\
    12 & Pick up the black remote and place it on the coffee table. \\
    13 & Open the laptop fully. \\
    \bottomrule
  \end{tabular*}
\end{table}

%% file: tables/supp_baseline_coverage.tex
\begin{table}[!t]
  \centering
  \caption{\textbf{Baseline success rates.} Percentage of test samples for which each baseline returns a valid trajectory; the last row counts them out of all 2,976 test samples. Dream2Flow is scored on the same samples with and without contact input.}
  \label{tab:supp:baseline-coverage}
  \footnotesize
  \setlength{\tabcolsep}{2.5pt}
  \begin{tabular}{@{}lcccccc@{}}
    \toprule
    Test set & AFUN & \shortstack{3D-\\HAMSTER} & \shortstack{Robo-\\Tracer} & \shortstack{Dream-\\2Flow} & \shortstack{General\\Flow} & \shortstack{Molmo-\\Motion} \\
    \midrule
    AFUN-test     & 100.0 & 100.0 & 100.0 & 99.2 & 100.0 & 100.0 \\
    SceneFun3D    & 100.0 & 99.9  & 99.3  & 95.3 & 100.0 & 100.0 \\
    RoboMIND2     & 100.0 & 100.0 & 100.0 & 96.8 & 100.0 & 97.4 \\
    DROID         & 100.0 & 100.0 & 100.0 & 99.0 & 100.0 & 100.0 \\
    MolmoSpaces   & 100.0 & 100.0 & 99.2  & 96.4 & 100.0 & 99.8 \\
    InternData-M1 & 100.0 & 100.0 & 99.8  & 98.7 & 100.0 & 99.6 \\
    LIBERO        & 100.0 & 100.0 & 99.0  & 99.6 & 100.0 & 100.0 \\
    \midrule
    All (count)   & 2,976 & 2,975 & 2,958 & 2,907 & 2,976 & 2,969 \\
    \bottomrule
  \end{tabular}
\end{table}

%% file: tables/supp_depth_source.tex
\begin{table*}[t]
  \centering
  \caption{\textbf{Dataset depth versus metric depth estimated from RGB.} \emph{Dataset} uses the metric depth provided with each test set; \emph{RGB only} replaces it with MoGe-2 estimates computed from the observed image, without scale alignment. Errors in cm (lower is better), without contact-point input. The \emph{Dataset} rows are those of Tab.~1 of the main paper; the \emph{RGB only} rows cover the 2,975 samples for which every method returns a trajectory. Groups average their test sets with equal weight, and All averages all seven.}
  \label{tab:supp:depth-source}
  \footnotesize
  \setlength{\tabcolsep}{1.5pt}
  \begin{tabular}{@{}ll@{\hspace{4pt}}cccc@{\hspace{4pt}}cccc@{\hspace{4pt}}cccc@{\hspace{4pt}}cccc@{}}
    \toprule
    & & \multicolumn{4}{c}{AFUN-eval} & \multicolumn{4}{c}{Robot test sets} & \multicolumn{4}{c}{LIBERO} & \multicolumn{4}{c}{All} \\
    \cmidrule(lr){3-6}\cmidrule(lr){7-10}\cmidrule(lr){11-14}\cmidrule(l){15-18}
    Method & Depth & ADE\textsubscript{a} & FDE\textsubscript{a} & ADE\textsubscript{r} & FDE\textsubscript{r} & ADE\textsubscript{a} & FDE\textsubscript{a} & ADE\textsubscript{r} & FDE\textsubscript{r} & ADE\textsubscript{a} & FDE\textsubscript{a} & ADE\textsubscript{r} & FDE\textsubscript{r} & ADE\textsubscript{a} & FDE\textsubscript{a} & ADE\textsubscript{r} & FDE\textsubscript{r} \\
    \midrule
    \multirow{2}{*}{AFUN~\cite{wang2026afun}} & Dataset & 22.5 & 28.1 & 12.0 & 20.4 & 28.2 & 30.9 & 19.1 & 30.7 & 21.1 & 26.4 & 18.6 & 32.4 & 24.7 & 29.1 & 16.0 & 26.5 \\
    & RGB only & 28.9 & 32.9 & 12.0 & 20.3 & 31.7 & 35.5 & 19.2 & 31.2 & 38.5 & 42.3 & 18.7 & 33.5 & 31.5 & 35.4 & 16.0 & 26.9 \\
    \midrule
    \multirow{2}{*}{3D-HAMSTER~\cite{hwang2026hamster3d}} & Dataset & 40.9 & 46.7 & 16.6 & 28.7 & 13.8 & 13.4 & 11.4 & 15.1 & 27.7 & 30.1 & 16.8 & 27.7 & 27.4 & 30.1 & 14.4 & 22.7 \\
    & RGB only & 44.4 & 49.9 & 16.8 & 28.9 & 17.4 & 16.0 & 12.2 & 16.8 & 37.1 & 37.9 & 16.5 & 26.3 & 31.8 & 33.7 & 14.8 & 23.4 \\
    \midrule
    \multirow{2}{*}{\method} & Dataset & \textbf{18.5} & \textbf{21.6} & \textbf{9.9} & \textbf{16.8} & \textbf{8.3} & \textbf{8.7} & \textbf{6.9} & \textbf{9.0} & \textbf{16.3} & \textbf{13.1} & \textbf{13.4} & \textbf{22.4} & \textbf{13.8} & \textbf{14.8} & \textbf{9.1} & \textbf{14.3} \\
    & RGB only & 25.4 & 28.2 & \textbf{9.9} & 17.0 & 11.6 & 12.3 & 7.3 & 9.8 & 27.5 & 22.1 & 14.1 & 24.0 & 19.8 & 20.5 & 9.4 & 14.9 \\
    \bottomrule
  \end{tabular}
\end{table*}

%% file: figures/supp_qualitative.tex
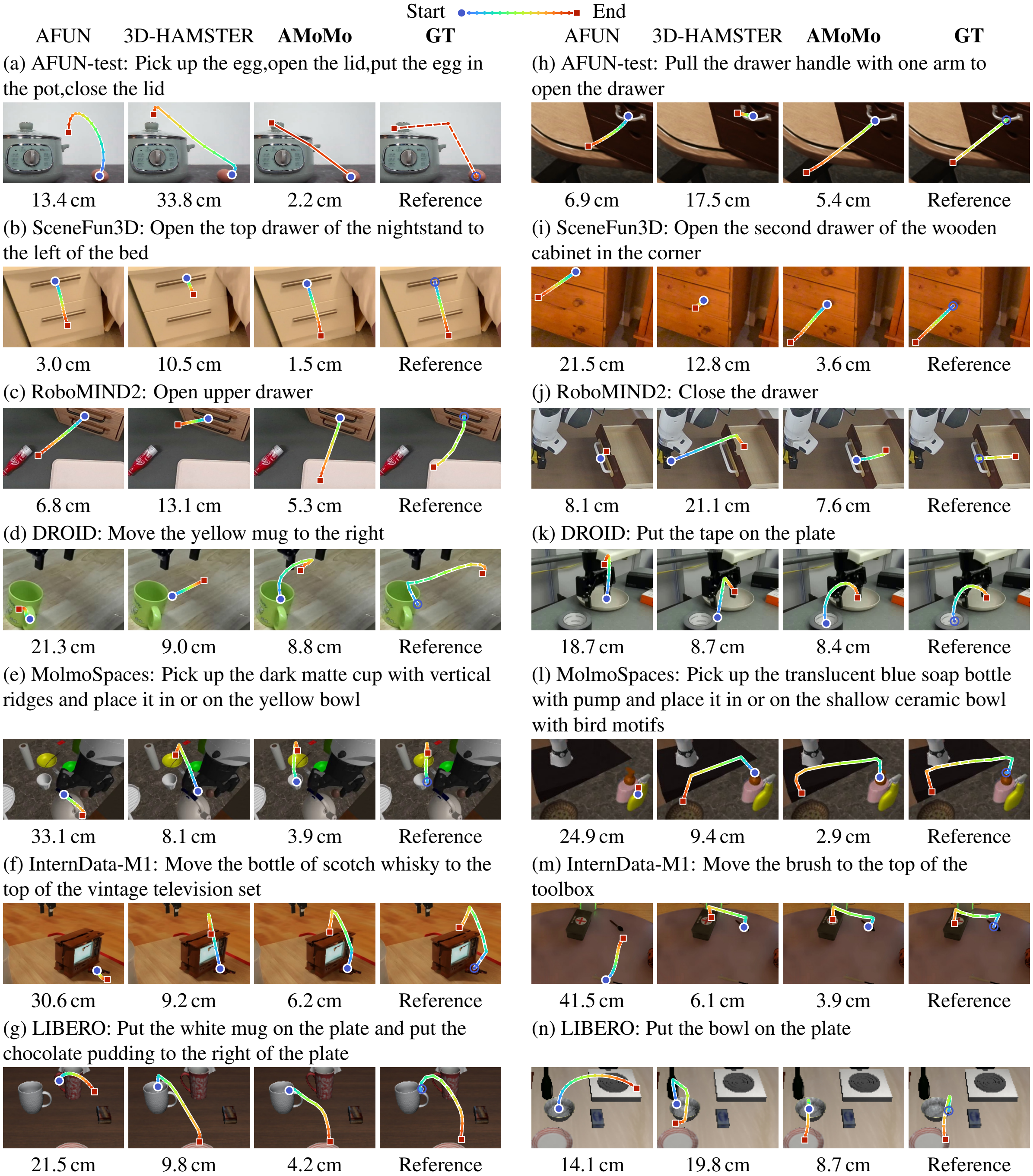
\begin{figure*}[t]
  \centering
  \makebox[\linewidth][c]{\input{fig/trajectory_legend.tex}}\\[0pt]
  \begin{minipage}{0.9\linewidth}\input{fig/supp_qualitative.tex}\end{minipage}
  \caption{\textbf{Additional qualitative comparison without contact-point input.} Two examples from each of the seven test sets. Trajectories are projected onto the observed RGB images; circles mark contact points, squares mark endpoints, and colours run from blue (start) to red (end). Values report ADE\textsubscript{a} in cm.}
  \label{fig:supp:qualitative}
\end{figure*}

%% file: fig/supp_qualitative.tex
\begingroup
\normalfont\small\color{black}
\setlength{\tabcolsep}{0pt}
\renewcommand{\arraystretch}{1}
\newcommand{\QualitativePanelWidth}{0.1176125\linewidth}
\newcommand{\QualitativeGap}{\noalign{\vskip1pt}}
\begin{tabular}{@{}c@{\hspace{0.00485\linewidth}}c@{\hspace{0.00485\linewidth}}c@{\hspace{0.00485\linewidth}}c@{\hspace{0.03\linewidth}}c@{\hspace{0.00485\linewidth}}c@{\hspace{0.00485\linewidth}}c@{\hspace{0.00485\linewidth}}c@{}}
\makebox[\QualitativePanelWidth]{AFUN} &
\makebox[\QualitativePanelWidth]{3D-HAMSTER} &
\makebox[\QualitativePanelWidth]{\textbf{\method}} &
\makebox[\QualitativePanelWidth]{\textbf{GT}} &
\makebox[\QualitativePanelWidth]{AFUN} &
\makebox[\QualitativePanelWidth]{3D-HAMSTER} &
\makebox[\QualitativePanelWidth]{\textbf{\method}} &
\makebox[\QualitativePanelWidth]{\textbf{GT}} \\
\QualitativeGap
\multicolumn{4}{@{}l@{\hspace{0.03\linewidth}}}{\parbox[t]{0.485\linewidth}{\raggedright\strut (a) AFUN-test: Pick up the egg,open the lid,put the egg in the pot,close the lid\strut}} &
\multicolumn{4}{@{}l@{}}{\parbox[t]{0.485\linewidth}{\raggedright\strut (h) AFUN-test: Pull the drawer handle with one arm to open the drawer\strut}}\\[1pt]
\includegraphics[width=\QualitativePanelWidth]{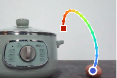} &
\includegraphics[width=\QualitativePanelWidth]{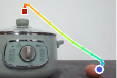} &
\includegraphics[width=\QualitativePanelWidth]{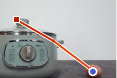} &
\includegraphics[width=\QualitativePanelWidth]{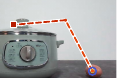} &
\includegraphics[width=\QualitativePanelWidth]{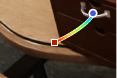} &
\includegraphics[width=\QualitativePanelWidth]{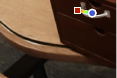} &
\includegraphics[width=\QualitativePanelWidth]{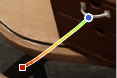} &
\includegraphics[width=\QualitativePanelWidth]{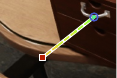} \\[-0.8pt]
13.4\,cm & 33.8\,cm & 2.2\,cm & Reference & 6.9\,cm & 17.5\,cm & 5.4\,cm & Reference \\
\QualitativeGap
\multicolumn{4}{@{}l@{\hspace{0.03\linewidth}}}{\parbox[t]{0.485\linewidth}{\raggedright\strut (b) SceneFun3D: Open the top drawer of the nightstand to the left of the bed\strut}} &
\multicolumn{4}{@{}l@{}}{\parbox[t]{0.485\linewidth}{\raggedright\strut (i) SceneFun3D: Open the second drawer of the wooden cabinet in the corner\strut}}\\[1pt]
\includegraphics[width=\QualitativePanelWidth]{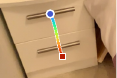} &
\includegraphics[width=\QualitativePanelWidth]{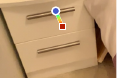} &
\includegraphics[width=\QualitativePanelWidth]{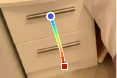} &
\includegraphics[width=\QualitativePanelWidth]{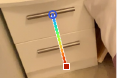} &
\includegraphics[width=\QualitativePanelWidth]{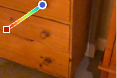} &
\includegraphics[width=\QualitativePanelWidth]{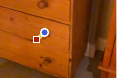} &
\includegraphics[width=\QualitativePanelWidth]{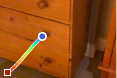} &
\includegraphics[width=\QualitativePanelWidth]{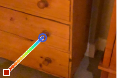} \\[-0.8pt]
3.0\,cm & 10.5\,cm & 1.5\,cm & Reference & 21.5\,cm & 12.8\,cm & 3.6\,cm & Reference \\
\QualitativeGap
\multicolumn{4}{@{}l@{\hspace{0.03\linewidth}}}{\parbox[t]{0.485\linewidth}{\raggedright\strut (c) RoboMIND2: Open upper drawer\strut}} &
\multicolumn{4}{@{}l@{}}{\parbox[t]{0.485\linewidth}{\raggedright\strut (j) RoboMIND2: Close the drawer\strut}}\\[1pt]
\includegraphics[width=\QualitativePanelWidth]{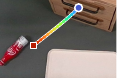} &
\includegraphics[width=\QualitativePanelWidth]{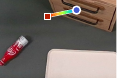} &
\includegraphics[width=\QualitativePanelWidth]{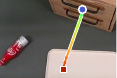} &
\includegraphics[width=\QualitativePanelWidth]{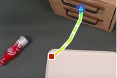} &
\includegraphics[width=\QualitativePanelWidth]{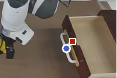} &
\includegraphics[width=\QualitativePanelWidth]{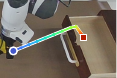} &
\includegraphics[width=\QualitativePanelWidth]{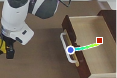} &
\includegraphics[width=\QualitativePanelWidth]{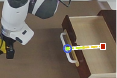} \\[-0.8pt]
6.8\,cm & 13.1\,cm & 5.3\,cm & Reference & 8.1\,cm & 21.1\,cm & 7.6\,cm & Reference \\
\QualitativeGap
\multicolumn{4}{@{}l@{\hspace{0.03\linewidth}}}{\parbox[t]{0.485\linewidth}{\raggedright\strut (d) DROID: Move the yellow mug to the right\strut}} &
\multicolumn{4}{@{}l@{}}{\parbox[t]{0.485\linewidth}{\raggedright\strut (k) DROID: Put the tape on the plate\strut}}\\[1pt]
\includegraphics[width=\QualitativePanelWidth]{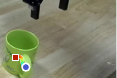} &
\includegraphics[width=\QualitativePanelWidth]{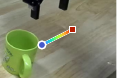} &
\includegraphics[width=\QualitativePanelWidth]{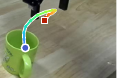} &
\includegraphics[width=\QualitativePanelWidth]{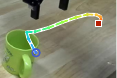} &
\includegraphics[width=\QualitativePanelWidth]{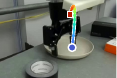} &
\includegraphics[width=\QualitativePanelWidth]{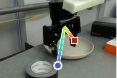} &
\includegraphics[width=\QualitativePanelWidth]{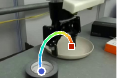} &
\includegraphics[width=\QualitativePanelWidth]{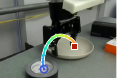} \\[-0.8pt]
21.3\,cm & 9.0\,cm & 8.8\,cm & Reference & 18.7\,cm & 8.7\,cm & 8.4\,cm & Reference \\
\QualitativeGap
\multicolumn{4}{@{}l@{\hspace{0.03\linewidth}}}{\parbox[t]{0.485\linewidth}{\raggedright\strut (e) MolmoSpaces: Pick up the dark matte cup with vertical ridges and place it in or on the yellow bowl\strut}} &
\multicolumn{4}{@{}l@{}}{\parbox[t]{0.485\linewidth}{\raggedright\strut (l) MolmoSpaces: Pick up the translucent blue soap bottle with pump and place it in or on the shallow ceramic bowl with bird motifs\strut}}\\[1pt]
\includegraphics[width=\QualitativePanelWidth]{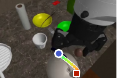} &
\includegraphics[width=\QualitativePanelWidth]{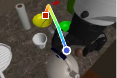} &
\includegraphics[width=\QualitativePanelWidth]{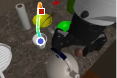} &
\includegraphics[width=\QualitativePanelWidth]{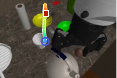} &
\includegraphics[width=\QualitativePanelWidth]{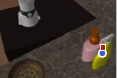} &
\includegraphics[width=\QualitativePanelWidth]{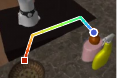} &
\includegraphics[width=\QualitativePanelWidth]{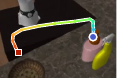} &
\includegraphics[width=\QualitativePanelWidth]{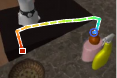} \\[-0.8pt]
33.1\,cm & 8.1\,cm & 3.9\,cm & Reference & 24.9\,cm & 9.4\,cm & 2.9\,cm & Reference \\
\QualitativeGap
\multicolumn{4}{@{}l@{\hspace{0.03\linewidth}}}{\parbox[t]{0.485\linewidth}{\raggedright\strut (f) InternData-M1: Move the bottle of scotch whisky to the top of the vintage television set\strut}} &
\multicolumn{4}{@{}l@{}}{\parbox[t]{0.485\linewidth}{\raggedright\strut (m) InternData-M1: Move the brush to the top of the toolbox\strut}}\\[1pt]
\includegraphics[width=\QualitativePanelWidth]{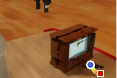} &
\includegraphics[width=\QualitativePanelWidth]{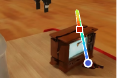} &
\includegraphics[width=\QualitativePanelWidth]{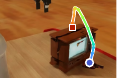} &
\includegraphics[width=\QualitativePanelWidth]{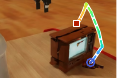} &
\includegraphics[width=\QualitativePanelWidth]{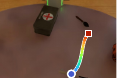} &
\includegraphics[width=\QualitativePanelWidth]{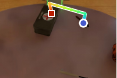} &
\includegraphics[width=\QualitativePanelWidth]{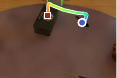} &
\includegraphics[width=\QualitativePanelWidth]{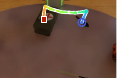} \\[-0.8pt]
30.6\,cm & 9.2\,cm & 6.2\,cm & Reference & 41.5\,cm & 6.1\,cm & 3.9\,cm & Reference \\
\QualitativeGap
\multicolumn{4}{@{}l@{\hspace{0.03\linewidth}}}{\parbox[t]{0.485\linewidth}{\raggedright\strut (g) LIBERO: Put the white mug on the plate and put the chocolate pudding to the right of the plate\strut}} &
\multicolumn{4}{@{}l@{}}{\parbox[t]{0.485\linewidth}{\raggedright\strut (n) LIBERO: Put the bowl on the plate\strut}}\\[1pt]
\includegraphics[width=\QualitativePanelWidth]{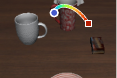} &
\includegraphics[width=\QualitativePanelWidth]{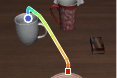} &
\includegraphics[width=\QualitativePanelWidth]{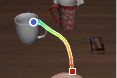} &
\includegraphics[width=\QualitativePanelWidth]{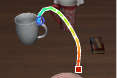} &
\includegraphics[width=\QualitativePanelWidth]{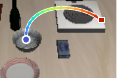} &
\includegraphics[width=\QualitativePanelWidth]{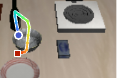} &
\includegraphics[width=\QualitativePanelWidth]{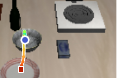} &
\includegraphics[width=\QualitativePanelWidth]{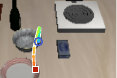} \\[-0.8pt]
21.5\,cm & 9.8\,cm & 4.2\,cm & Reference & 14.1\,cm & 19.8\,cm & 8.7\,cm & Reference \\
\end{tabular}
\endgroup

%% file: main.bib
@String(CVPR  = {CVPR})

@String(ICCV  = {ICCV})

@String(ECCV  = {ECCV})

@String(NIPS  = {NeurIPS})

@String(ICLR  = {ICLR})

@String(CoRL = {CoRL})

@String(ICML = {ICML})

@String(RSS  = {RSS})

@String(IROS = {IROS})

@String(ARXIV = {arXiv})

@article{wang2026afun,
  author  = {Zhaoning Wang and Yi Zhong and Jiawei Fu and Henrik I. Christensen and others},
  title   = {{AFUN}: Towards an Affordance Foundation Model for Functionality Understanding},
  journal = {arXiv preprint arXiv:2606.02551},
  eprint  = {2606.02551},
  year    = {2026}
}

@inproceedings{hwang2026hamster3d,
  author  = {Dongyoon Hwang and Byungkun Lee and Dongjin Kim and Hyojin Jang and others},
  title   = {{3D-HAMSTER}: Bridging Planning and Control in Hierarchical Vision Language Action Models through {3D} Trajectory Guidance},
  booktitle = IROS,
  eprint  = {2606.31329},
  year    = {2026}
}

@inproceedings{li2025hamster,
  author    = {Yi Li and Yuquan Deng and Jesse Zhang and Joel Jang and others},
  title     = {{HAMSTER}: Hierarchical Action Models for Open-World Robot Manipulation},
  booktitle = ICLR,
  year      = {2025}
}

@article{lee2025molmoact,
  author  = {Jason Lee and Jiafei Duan and Haoquan Fang and others},
  title   = {{MolmoAct}: Action Reasoning Models that can Reason in Space},
  journal = {arXiv preprint arXiv:2508.07917},
  eprint  = {2508.07917},
  year    = {2025}
}

@inproceedings{bahl2023vrb,
  author    = {Shikhar Bahl and Russell Mendonca and Lili Chen and Unnat Jain and others},
  title     = {Affordances from Human Videos as a Versatile Representation for Robotics},
  booktitle = CVPR,
  year      = {2023}
}

@inproceedings{yuan2024generalflow,
  author    = {Chengbo Yuan and Chuan Wen and Tong Zhang and Yang Gao},
  title     = {General Flow as Foundation Affordance for Scalable Robot Learning},
  booktitle = CoRL,
  year      = {2024}
}

@inproceedings{mo2021where2act,
  author    = {Kaichun Mo and Leonidas Guibas and Mustafa Mukadam and Abhinav Gupta and others},
  title     = {{Where2Act}: From Pixels to Actions for Articulated {3D} Objects},
  booktitle = ICCV,
  year      = {2021}
}

@inproceedings{eisner2022flowbot3d,
  author    = {Ben Eisner and Harry Zhang and David Held},
  title     = {{FlowBot3D}: Learning {3D} Articulation Flow to Manipulate Articulated Objects},
  booktitle = RSS,
  year      = {2022}
}

@article{wan2025,
  author  = {{Team Wan} and Ang Wang and Baole Ai and Bin Wen and others},
  title   = {Wan: Open and Advanced Large-Scale Video Generative Models},
  journal = {arXiv preprint arXiv:2503.20314},
  eprint  = {2503.20314},
  year    = {2025}
}

@inproceedings{du2023unipi,
  author    = {Yilun Du and Sherry Yang and Bo Dai and Hanjun Dai and others},
  title     = {Learning Universal Policies via Text-Guided Video Generation},
  booktitle = NIPS,
  year      = {2023}
}

@article{bharadhwaj2024gen2act,
  author  = {Homanga Bharadhwaj and Debidatta Dwibedi and Abhinav Gupta and Shubham Tulsiani and others},
  title   = {{Gen2Act}: Human Video Generation in Novel Scenarios enables Generalizable Robot Manipulation},
  journal = {arXiv preprint arXiv:2409.16283},
  eprint  = {2409.16283},
  year    = {2024}
}

@article{li2025novaflow,
  author  = {Hongyu Li and Lingfeng Sun and Yafei Hu and others},
  title   = {{NovaFlow}: Zero-Shot Manipulation via Actionable Flow from Generated Videos},
  journal = {arXiv preprint arXiv:2510.08568},
  eprint  = {2510.08568},
  year    = {2025}
}

@article{dharmarajan2025dream2flow,
  author  = {Dharmarajan, Karthik and Huang, Wenlong and Wu, Jiajun and Fei-Fei, Li and Zhang, Ruohan},
  title   = {{Dream2Flow}: Bridging Video Generation and Open-World Manipulation with {3D} Object Flow},
  journal = {arXiv preprint arXiv:2512.24766},
  eprint  = {2512.24766},
  year    = {2025}
}

@article{karaev2024cotracker3,
  author  = {Nikita Karaev and Iurii Makarov and Jianyuan Wang and Natalia Neverova and others},
  title   = {{CoTracker3}: Simpler and Better Point Tracking by Pseudo-Labelling Real Videos},
  journal = {arXiv preprint arXiv:2410.11831},
  eprint  = {2410.11831},
  year    = {2024}
}

@inproceedings{lipman2023flow,
  author    = {Yaron Lipman and Ricky T. Q. Chen and Heli Ben-Hamu and Maximilian Nickel and others},
  title     = {Flow Matching for Generative Modeling},
  booktitle = ICLR,
  year      = {2023}
}

@inproceedings{hu2024vpp,
  author    = {Yucheng Hu and Yanjiang Guo and Pengchao Wang and Xiaoyu Chen and Yen-Jen Wang and Jianke Zhang and Koushil Sreenath and Chaochao Lu and Jianyu Chen},
  title     = {Video Prediction Policy: A Generalist Robot Policy with Predictive Visual Representations},
  booktitle = ICML,
  url       = {https://proceedings.mlr.press/v267/hu25g.html},
  year      = {2025}
}

@inproceedings{wen2024vidman,
  author    = {Youpeng Wen and Junfan Lin and Yi Zhu and Jianhua Han and Hang Xu and Shen Zhao and Xiaodan Liang},
  title     = {{VidMan}: Exploiting Implicit Dynamics from Video Diffusion Model for Effective Robot Manipulation},
  booktitle = NIPS,
  url       = {https://proceedings.neurips.cc/paper_files/paper/2024/hash/481c70828a4ff20d31a646cc6cc95f3d-Abstract-Conference.html},
  year      = {2024}
}

@article{yuan2026fastwam,
  author  = {Tianyuan Yuan and Zibin Dong and Yicheng Liu and Hang Zhao},
  title   = {{Fast-WAM}: Do World Action Models Need Test-time Future Imagination?},
  journal = {arXiv preprint arXiv:2603.16666},
  eprint  = {2603.16666},
  year    = {2026}
}

@article{kim2026cosmospolicy,
  author  = {Moo Jin Kim and Yihuai Gao and Tsung-Yi Lin and Yen-Chen Lin and Yunhao Ge and Grace Lam and Percy Liang and Shuran Song and Ming-Yu Liu and Chelsea Finn and Jinwei Gu},
  title   = {{Cosmos Policy}: Fine-Tuning Video Models for Visuomotor Control and Planning},
  journal = {arXiv preprint arXiv:2601.16163},
  eprint  = {2601.16163},
  year    = {2026}
}

@inproceedings{li2026lingbotva,
  author    = {Lin Li and Qihang Zhang and Yiming Luo and Shuai Yang
               and Ruilin Wang and Luyao Zhang and Mingrui Yu and Zelin Gao
               and Nan Xue and Boyu Zhou and Xing Zhu and Mingyu Ding
               and Yujun Shen and Yinghao Xu},
  title     = {{Causal World Modeling for Robot Control}},
  booktitle = RSS,
  year      = {2026},
}

@inproceedings{khazatsky2024droid,
  author    = {Alexander Khazatsky and Karl Pertsch and Suraj Nair and others},
  title     = {{DROID}: A Large-Scale In-The-Wild Robot Manipulation Dataset},
  booktitle = RSS,
  year      = {2024}
}

@inproceedings{hu2022lora,
  author    = {Edward J. Hu and Yelong Shen and Phillip Wallis and Zeyuan Allen-Zhu and Yuanzhi Li and Shean Wang and Lu Wang and Weizhu Chen},
  title     = {{LoRA}: Low-Rank Adaptation of Large Language Models},
  booktitle = ICLR,
  year      = {2022}
}

@inproceedings{chung2023unimax,
  author    = {Hyung Won Chung and Noah Constant and Xavier Garcia and Adam Roberts and Yi Tay and Sharan Narang and Orhan Firat},
  title     = {{UniMax}: Fairer and More Effective Language Sampling for Large-Scale Multilingual Pretraining},
  booktitle = ICLR,
  year      = {2023}
}

@inproceedings{loshchilov2019adamw,
  author    = {Ilya Loshchilov and Frank Hutter},
  title     = {Decoupled Weight Decay Regularization},
  booktitle = ICLR,
  year      = {2019}
}

@inproceedings{delitzas2024scenefun3d,
  author    = {Alexandros Delitzas and Ay{\c{c}}a Takmaz and Federico Tombari and Robert Sumner and Marc Pollefeys and Francis Engelmann},
  title     = {{SceneFun3D}: Fine-Grained Functionality and Affordance Understanding in {3D} Scenes},
  booktitle = CVPR,
  year      = {2024}
}

@article{hou2025robomind2,
  author  = {Chengkai Hou and Kun Wu and Jiaming Liu and Zhengping Che and others},
  title   = {{RoboMIND 2.0}: A Multimodal, Bimanual Mobile Manipulation Dataset for Generalizable Embodied Intelligence},
  journal = {arXiv preprint arXiv:2512.24653},
  eprint  = {2512.24653},
  year    = {2025},
  url     = {https://arxiv.org/abs/2512.24653}
}

@misc{internmanip2025,
  author       = {{InternManip Contributors}},
  title        = {{InternManip}: An All-in-one Robot Manipulation Learning Suite for Policy Models Training and Evaluation on Various Datasets and Benchmarks},
  howpublished = {GitHub},
  url          = {https://github.com/InternRobotics/InternManip},
  year         = {2025}
}

@article{kim2026molmospaces,
  title={{MolmoSpaces}: A Large-Scale Open Ecosystem for Robot Navigation and Manipulation},
  author={Kim, Yejin and Pumacay, Wilbert and Rayyan, Omar and Argus, Max and Han, Winson and VanderBilt, Eli and Salvador, Jordi and Deshpande, Abhay and Hendrix, Rose and Jauhri, Snehal and others},
  journal = {arXiv preprint arXiv:2602.11337},
  eprint  = {2602.11337},
  year={2026}
}

@inproceedings{wu2022vatmart,
  author    = {Ruihai Wu and Yan Zhao and Kaichun Mo and Zizheng Guo and Yian Wang and Tianhao Wu and Qingnan Fan and Xuelin Chen and Leonidas Guibas and Hao Dong},
  title     = {{VAT-Mart}: Learning Visual Action Trajectory Proposals for Manipulating {3D} {ARTiculated} Objects},
  booktitle = ICLR,
  year      = {2022}
}

@inproceedings{bharadhwaj2024track2act,
  author    = {Homanga Bharadhwaj and Roozbeh Mottaghi and Abhinav Gupta and Shubham Tulsiani},
  title     = {{Track2Act}: Predicting Point Tracks from Internet Videos Enables Generalizable Robot Manipulation},
  booktitle = ECCV,
  year      = {2024}
}

@inproceedings{yuan2024robopoint,
  author    = {Wentao Yuan and Jiafei Duan and Valts Blukis and Wilbert Pumacay and Ranjay Krishna and Adithyavairavan Murali and Arsalan Mousavian and Dieter Fox},
  title     = {{RoboPoint}: A Vision-Language Model for Spatial Affordance Prediction in Robotics},
  booktitle = CoRL,
  year      = {2024}
}

@article{zhang2026molmomotion,
  author  = {Jianing Zhang and Chenhao Zheng and Yajun Yang and Max Argus and Rustin Soraki and others},
  title   = {{MolmoMotion}: Forecasting Point Trajectories in {3D} with Language Instruction},
  journal = {arXiv preprint arXiv:2606.18558},
  eprint  = {2606.18558},
  year    = {2026}
}

@article{nam2026trackcraft3r,
  author  = {Jisu Nam and Jahyeok Koo and Soowon Son and Jaewoo Jung and Honggyu An and Junhwa Hur and Seungryong Kim},
  title   = {{TrackCraft3R}: Repurposing Video Diffusion Transformers for Dense {3D} Tracking},
  journal = {arXiv preprint arXiv:2605.12587},
  eprint  = {2605.12587},
  year    = {2026}
}

@article{bharadhwaj2026motionforesight,
  author  = {Homanga Bharadhwaj and Yash Jangir},
  title   = {{MotionForesight}: Re-purposing Video Models for Future {3D} Scene-Flow Prediction},
  journal = {arXiv preprint arXiv:2607.16192},
  eprint  = {2607.16192},
  year    = {2026}
}

@inproceedings{huang2026threedway,
  author    = {Ziqin Huang and Yingyue Li and Chenyangguang Zhang and Ruida Zhang and Yuxin Chen and Gu Wang and Xingyu Liu and Masayoshi Tomizuka and Xiangyang Ji},
  title     = {{3DWay}: Generalizing Robot Manipulation via {3D} Consistent Waypoints},
  booktitle = ECCV,
  year      = {2026}
}

@article{ding2026dreamtraj,
  author  = {Tongsheng Ding and Zhen Luo and Yixuan Yang and Boyu Wang and Luyang Xie and Jinyu Yang and Feng Zheng},
  title   = {{DreamTraj}: Generating 6-{DoF} Object Trajectories by Reading Unrendered Video Diffusion Latents},
  journal = {arXiv preprint arXiv:2608.00486},
  eprint  = {2608.00486},
  year    = {2026}
}

@inproceedings{liu2022joint,
  title     = {Joint Hand Motion and Interaction Hotspots Prediction from Egocentric Videos},
  author    = {Shaowei Liu and Subarna Tripathi and Somdeb Majumdar and Xiaolong Wang},
  booktitle = CVPR,
  year      = {2022}
}

@inproceedings{wen2026fastfoundationstereo,
  author    = {Bowen Wen and Shaurya Dewan and Stan Birchfield},
  title     = {{Fast-FoundationStereo}: Real-Time Zero-Shot Stereo Matching},
  booktitle = CVPR,
  eprint    = {2512.11130},
  year      = {2026},
  url       = {https://openaccess.thecvf.com/content/CVPR2026/html/Wen_Fast-FoundationStereo_Real-Time_Zero-Shot_Stereo_Matching_CVPR_2026_paper.html}
}

@article{blattmann2023stablevideo,
  author  = {Andreas Blattmann and Tim Dockhorn and Sumith Kulal and Daniel Mendelevitch and others},
  title   = {{Stable Video Diffusion}: Scaling Latent Video Diffusion Models to Large Datasets},
  journal = {arXiv preprint arXiv:2311.15127},
  eprint  = {2311.15127},
  year    = {2023},
  url     = {https://arxiv.org/abs/2311.15127}
}

@inproceedings{ji2025robobrain,
  author    = {Yuheng Ji and Huajie Tan and Jiayu Shi and Xiaoshuai Hao and others},
  title     = {{RoboBrain}: A Unified Brain Model for Robotic Manipulation from Abstract to Concrete},
  booktitle = CVPR,
  eprint    = {2502.21257},
  year      = {2025}
}

@article{team2025robobrain2,
  author  = {{BAAI RoboBrain Team}},
  title   = {{RoboBrain 2.0} Technical Report},
  journal = {arXiv preprint arXiv:2507.02029},
  eprint  = {2507.02029},
  year    = {2025}
}

@article{tan2026robobrain25,
  author  = {Huajie Tan and Enshen Zhou and Zhiyu Li and Yijie Xu and others},
  title   = {{RoboBrain 2.5}: Depth in Sight, Time in Mind},
  journal = {arXiv preprint arXiv:2601.14352},
  eprint  = {2601.14352},
  year    = {2026}
}

@inproceedings{zhou2025robotracer,
  author    = {Enshen Zhou and Yibo Li and Jingkun An and Jiayuan Zhang and others},
  title     = {Towards Spatial Trace with Reasoning in Vision-Language Models for Robotics},
  booktitle = ECCV,
  eprint    = {2512.13660},
  year      = {2026}
}

@inproceedings{oh2026vlaff,
  author    = {Jihoon Oh and Kento Kawaharazuka and Kei Okada},
  title     = {{VLAff}: Vision-Language-Affordance Model for Unified Actionable Affordances},
  booktitle = IROS,
  eprint    = {2608.05215},
  year      = {2026}
}

@inproceedings{lee2026mu0,
  author    = {Seungjae Lee and Yoonkyo Jung and Jusuk Lee and Jonghun Shin and others},
  title     = {$\mu_0$: A Scalable {3D} Interaction-Trace World Model},
  booktitle = CoRL,
  eprint    = {2606.13769},
  year      = {2026}
}

@inproceedings{yoshida2025egotraj,
  author    = {Tomoya Yoshida and Shuhei Kurita and Taichi Nishimura and Shinsuke Mori},
  title     = {Generating {6DoF} Object Manipulation Trajectories from Action Description in Egocentric Vision},
  booktitle = CVPR,
  eprint    = {2506.03605},
  year      = {2025}
}

@inproceedings{chen2025vidbot,
  author    = {Hanzhi Chen and Boyang Sun and Anran Zhang and Marc Pollefeys and Stefan Leutenegger},
  title     = {{VidBot}: Learning Generalizable {3D} Actions from In-the-Wild {2D} Human Videos for Zero-Shot Robotic Manipulation},
  booktitle = CVPR,
  eprint    = {2503.07135},
  year      = {2025}
}

@article{lee2025tracegen,
  author  = {Seungjae Lee and Yoonkyo Jung and Inkook Chun and Yao-Chih Lee and others},
  title   = {{TraceGen}: World Modeling in {3D} Trace Space Enables Learning from Cross-Embodiment Videos},
  journal = {arXiv preprint arXiv:2511.21690},
  eprint  = {2511.21690},
  year    = {2025}
}

@article{wang2026mowam,
  author  = {Jiayu Wang and Bin Zhu and Yue Yu and Jingjing Chen},
  title   = {{MoWAM}: Explicit Future Motion Prediction for Efficient World Action Models},
  journal = {arXiv preprint arXiv:2609.20709},
  eprint  = {2609.20709},
  year    = {2026}
}

@inproceedings{liu2024groundingdino,
  author    = {Shilong Liu and Zhaoyang Zeng and Tianhe Ren and Feng Li and Hao Zhang and Jie Yang and Qing Jiang and Chunyuan Li and Jianwei Yang and Hang Su and Jun Zhu and Lei Zhang},
  title     = {Grounding {DINO}: Marrying {DINO} with Grounded Pre-Training for Open-Set Object Detection},
  booktitle = ECCV,
  year      = {2024}
}

@inproceedings{xiao2025spatialtrackerv2,
  author    = {Yuxi Xiao and Jianyuan Wang and Nan Xue and Nikita Karaev and Yuri Makarov and Bingyi Kang and Xing Zhu and Hujun Bao and Yujun Shen and Xiaowei Zhou},
  title     = {{SpatialTrackerV2}: {3D} Point Tracking Made Easy},
  booktitle = ICCV,
  eprint    = {2507.12462},
  year      = {2025}
}

@inproceedings{radford2021clip,
  author    = {Alec Radford and Jong Wook Kim and Chris Hallacy and Aditya Ramesh and Gabriel Goh and Sandhini Agarwal and Girish Sastry and Amanda Askell and Pamela Mishkin and Jack Clark and Gretchen Krueger and Ilya Sutskever},
  title     = {Learning Transferable Visual Models From Natural Language Supervision},
  booktitle = ICML,
  year      = {2021}
}

@inproceedings{ravi2025sam2,
  author    = {Nikhila Ravi and Valentin Gabeur and Yuan-Ting Hu and Ronghang Hu and Chaitanya Ryali and Tengyu Ma and Haitham Khedr and Roman R{\"a}dle and Chloe Rolland and Laura Gustafson and Eric Mintun and Junting Pan and Kalyan Vasudev Alwala and Nicolas Carion and Chao-Yuan Wu and Ross Girshick and Piotr Doll{\'a}r and Christoph Feichtenhofer},
  title     = {{SAM} 2: Segment Anything in Images and Videos},
  booktitle = ICLR,
  year      = {2025}
}

@inproceedings{liu2023libero,
  title     = {{LIBERO}: Benchmarking Knowledge Transfer for Lifelong Robot Learning},
  author    = {Liu, Bo and Zhu, Yifeng and Gao, Chongkai and Feng, Yihao and Liu, Qiang and Zhu, Yuke and Stone, Peter},
  booktitle = NIPS,
  year      = {2023}
}

@inproceedings{ranftl2021dpt,
  title={Vision transformers for dense prediction},
  author={Ranftl, Ren{\'e} and Bochkovskiy, Alexey and Koltun, Vladlen},
  booktitle=ICCV,
  year={2021},
}

@inproceedings{wang2025moge2,
  author = {Ruicheng Wang and Sicheng Xu and Yue Dong and Yu Deng and Jianfeng Xiang and Zelong Lv and Guangzhong Sun and Xin Tong and Jiaolong Yang},
  title = {{MoGe-2}: Accurate Monocular Geometry with Metric Scale and Sharp Details},
  booktitle = NIPS,
  year = {2025},
}

@InProceedings{Sun_2018_ECCV,
author = {Sun, Xiao and Xiao, Bin and Wei, Fangyin and Liang, Shuang and Wei, Yichen},
title = {Integral Human Pose Regression},
booktitle = {Proceedings of the European Conference on Computer Vision (ECCV)},
year = {2018}
}

@inproceedings{difftrack,
  author    = {Jisu Nam and Soowon Son and Dahyun Chung and Jiyoung Kim and Siyoon Jin and Junhwa Hur and Seungryong Kim},
  title     = {Emergent Temporal Correspondences from Video Diffusion Transformers},
  booktitle = NIPS,
  year      = {2025}
}

@inproceedings{track4d,
  author    = {Yushi Lan and Zeren Jiang and Kelvin Li and Xingang Pan and Chuanxia Zheng and Andrea Vedaldi},
  title     = {{Track4D}: Representing Dense {3D} Tracking for Video Diffusion Models},
  booktitle = NIPS,
  year      = {2026}
}

@inproceedings{pointprompting,
  author    = {Ayush Shrivastava and Sanyam Mehta and Daniel Geng and Andrew Owens},
  title     = {Point Prompting: Counterfactual Tracking with Video Diffusion Models},
  booktitle = ICLR,
  year      = {2026}
}

@article{gensight,
  author  = {Haitang Feng and Zhuoman Liu and Zhennan Wang and Sheng Wang and Juelin Li and Chengzhi Zhao and Hexiang Wei and Lin Shao},
  title   = {Seeing and Imagining as One: Unified Video Generation and {4D} Perception for Embodied World Modeling},
  journal = {arXiv preprint arXiv:2610.39232},
  eprint  = {2610.39232},
  year    = {2026}
}

@inproceedings{genception,
  author    = {Letian Wang and Chuhan Zhang and Rishabh Kabra and Jasper Uijlings and Steven Waslander and Andrew Zisserman and Joao Carreira and Kaiming He and Misha Andriluka and Eduard Gabriel Bazavan and Andrei Zanfir and Cristian Sminchisescu},
  title     = {Video Generation Models are General-Purpose Vision Learners},
  booktitle = ECCV,
  year      = {2026}
}

@article{3dflowaction,
  author  = {Hongyan Zhi and Peihao Chen and Siyuan Zhou and Yubo Dong and Quanxi Wu and Lei Han and Mingkui Tan},
  title   = {{3DFlowAction}: Learning Cross-Embodiment Manipulation from {3D} Flow World Model},
  journal = {arXiv preprint arXiv:2506.06199},
  eprint  = {2506.06199},
  year    = {2025}
}

@article{mtwam,
  author  = {Yiguang Yang and Jiankun Peng and Xiaoming Wang and Yiran Zhang and Zhibo Fang},
  title   = {{MT-WAM}: Reorienting the One-Pass Predictive Representation Toward Action Generation},
  journal = {arXiv preprint arXiv:2609.21474},
  eprint  = {2609.21474},
  year    = {2026}
}

@inproceedings{lamp,
  author    = {Xinkai Wang and Chenyi Wang and Yifu Xu and Mingzhe Ye and Fucheng Zhang and Jialin Tian and Xinyu Zhan and Lifeng Zhu and Cewu Lu and Lixin Yang},
  title     = {{LaMP}: Learning Vision-Language-Action Policy with {3D} Scene Flow as Latent Motion Prior},
  booktitle = ECCV,
  year      = {2026}
}

@article{4dwam,
  author  = {Lishan Yang and Wenxuan Song and Xi Wang and Pingyue Sheng and Zheng Fang and Ziyang Zhou and Junjie He and Haodong Yan and Jiayi Chen and Nan Sun and Qiao Sun and Pengwei Wang and Lingqiao Liu and Yan Wang and Yuxiang Gao and Feras Dayoub and Haoang Li},
  title   = {{4D-WAM}: Infusing Spatiotemporal Awareness into World Action Models through Trajectory Fields},
  journal = {arXiv preprint arXiv:2608.08023},
  eprint  = {2608.08023},
  year    = {2026}
}

@article{dido,
  author  = {Jing Lyu and Shuanghao Bai and Runze Xiao and Zhenyu Liao and Wenxing Tan and Zihan Tang and Ruochuan Shi and Cheng Peng and Yuheng Ji and Yihao Wang and Badong Chen and Pengwei Wang and Zhongyuan Wang and Xiaoguang Zhao},
  title   = {{DIDO}: Distilling Interaction-Centric Dynamics into One-Step Denoising for World Action Models},
  journal = {arXiv preprint arXiv:2609.15570},
  eprint  = {2609.15570},
  year    = {2026}
}

@article{lin2025depth,
  title={Depth anything 3: Recovering the visual space from any views},
  author={Lin, Haotong and Chen, Sili and Liew, Junhao and Chen, Donny Y and Li, Zhenyu and Shi, Guang and Feng, Jiashi and Kang, Bingyi},
  journal={arXiv preprint arXiv:2511.10647},
  year={2025}
}

@inproceedings{lei2026wmm,
  title     = {World Motion Models: Flexible Sequence Modeling of SE(3) Trajectories},
  author    = {Lei, Jiahui and Wang, Qianqian and Darrell, Trevor and Kanazawa, Angjoo},
  booktitle = NIPS,
  year      = {2026}
}

@article{vitra2025,
  author  = {Qixiu Li and Yu Deng and Yaobo Liang and Lin Luo and others},
  title   = {Scalable Vision-Language-Action Model Pretraining for Robotic Manipulation with Real-Life Human Activity Videos},
  journal = {arXiv preprint arXiv:2510.21571},
  eprint  = {2510.21571},
  year    = {2025}
}

@article{fang2023rh20t,
  author  = {Hao-Shu Fang and Hongjie Fang and Zhenyu Tang and Jirong Liu and others},
  title   = {{RH20T}: A Comprehensive Robotic Dataset for Learning Diverse Skills in One-Shot},
  journal = {arXiv preprint arXiv:2307.00595},
  eprint  = {2307.00595},
  year    = {2023}
}

@article{wu2024robomind,
  author  = {Kun Wu and Chengkai Hou and Jiaming Liu and Zhengping Che and others},
  title   = {{RoboMIND}: Benchmark on Multi-embodiment Intelligence Normative Data for Robot Manipulation},
  journal = {arXiv preprint arXiv:2412.13877},
  eprint  = {2412.13877},
  year    = {2024}
}

@article{bu2025agibot,
  author  = {{AgiBot-World-Contributors} and Qingwen Bu and Jisong Cai and Li Chen and others},
  title   = {{AgiBot World Colosseo}: A Large-scale Manipulation Platform for Scalable and Intelligent Embodied Systems},
  journal = {arXiv preprint arXiv:2503.06669},
  eprint  = {2503.06669},
  year    = {2025}
}

@article{mees2022calvin,
  author  = {Oier Mees and Lukas Hermann and Erick Rosete-Beas and Wolfram Burgard},
  title   = {{CALVIN}: A Benchmark for Language-Conditioned Policy Learning for Long-Horizon Robot Manipulation Tasks},
  journal = {IEEE Robotics and Automation Letters},
  volume  = {7},
  number  = {3},
  pages   = {7327--7334},
  year    = {2022}
}

@article{james2020rlbench,
  author  = {Stephen James and Zicong Ma and David Rovick Arrojo and Andrew J. Davison},
  title   = {{RLBench}: The Robot Learning Benchmark \& Learning Environment},
  journal = {IEEE Robotics and Automation Letters},
  volume  = {5},
  number  = {2},
  pages   = {3019--3026},
  year    = {2020}
}
